\documentclass[10pt,twocolumn,letterpaper]{article}

\usepackage{wacv}              

\usepackage{xcolor}
\definecolor{RoyalBlue}{RGB}{65, 105, 225}

\usepackage{multirow}
\usepackage{algorithm,algpseudocode}

\definecolor{wacvblue}{rgb}{0.21,0.49,0.74}
\usepackage[pagebackref,breaklinks,colorlinks,allcolors=wacvblue]{hyperref}

\def\wacvPaperID{19} 
\def\confName{WACV}
\def\confYear{2027}

\title{Location-Conditioned Crash Risk Estimation from Satellite Imagery}

\author{Ahmad Elallaf$^1$~~~ 
Noah Sizemore$^1$~~~ 
Yu Zhang$^2$~~~ 
Nathan Jacobs$^3$~~~ 
Gongbo Liang$^{1*}$\\
{\normalsize
$^1$Texas A\&M University-San Antonio~~~~~~~~~~~ 
$^2$Boise State University~~~~~~~~~~~ 
$^3$Washington University in St Louis}\\
{\tt\small 
\{aelal01, nsize01\}@jaguar.tamu.edu~
yzhang@boisestate.edu}\\
{\tt\small jacobsn@wustl.edu~~~ gliang@tamusa.edu}
}

\begin{document}
\maketitle

\begin{abstract}
Satellite imagery enables scalable estimation of roadway crash risk without ground-level sensing. Existing satellite-based models, however, infer risk from visual appearance alone and therefore cannot distinguish visually similar roadways situated in different geographic contexts. We present STARR, a probabilistic crash risk model that conditions a Beta-distribution output on geographic locations in addition to satellite imagery, and incorporates a shared cyclic prior over hour of day and day of week. A systematic comparison of four location encodings identifies the pretrained GeoCLIP encoder as the most effective. Relative to the image-only BetaRisk baseline, STARR reduces the Brier score from 0.1171 to 0.1118 and improves AUC from 0.8578 to 0.8743, averaged over three seeds, while retaining an informative selective-prediction signal. Location conditioning accounts for most of the ranking improvement, and combining it with the temporal prior yields the largest Brier reduction. Classical statistical baselines that use location and time without imagery perform substantially worse. On nine held-out U.S. cities drawn from different states and later years, STARR achieves a lower Brier score than BetaRisk in six cities, with weaker transfer in California, where imagery differs visibly from the training data. These results indicate that geographic conditioning can improve transfer beyond the training region, with gains that vary by region.
\end{abstract}    
\section{Introduction}
\vspace{-2.mm}
Road traffic crashes kill approximately 1.19 million people worldwide each year and remain the leading cause of death among young adults aged 5 to 29~\cite{who2023global}. Their economic burden is also substantial, costing most countries nearly 3\% of their GDP ($\approx$\$3.6 trillion annually)~\cite{naumann2025pedestrian}. In the United States alone, approximately 39,000 fatalities occur each year~\cite{nhtsa2025early}, yet proactive identification of high-risk roadway locations before crashes occur remains limited by the availability and cost of large-scale sensing infrastructure.

Recent work has shown that satellite imagery can estimate crash risk at scale without ground-level sensors~\cite{he2021inferring,liang2024unveiling}, and that probabilistic formulations predicting full Beta distributions over risk yield better-calibrated, uncertainty-aware predictions suited to safety-critical decision making~\cite{elallaf2026betarisk}. Calibration and uncertainty should not be secondary concerns in this domain. A model that is confidently wrong about a dangerous intersection may mislead decision makers, making trustworthiness as important as accuracy~\cite{guo2017calibration,liang2020improved}.

A fundamental limitation nevertheless persists across existing approaches, which treat risk as a function of visual appearance alone. In practice, crash risk depends on context that is not visible from above~\cite{champahom2023temporal,shabab2024systematic}. Two visually indistinguishable highway interchanges may carry different risk profiles shaped by traffic volume, regional driving norms, and surrounding infrastructure. Crash frequency also follows strong daily and weekly cycles that a single static prediction cannot express. Relying on appearance alone further creates brittleness under distribution shift, a failure mode well documented when deep models are deployed on data from sources unseen in training~\cite{wang2020inconsistent}. A model that has learned the look of risk in one set of cities has no mechanism to adapt when the visual statistics of an unseen city differ, which limits deployment beyond the regions represented in training.

We present STARR, a probabilistic fatal crash risk model that conditions a Beta-distribution output on geographic locations in addition to satellite imagery, and incorporates a shared cyclic prior over hour of day and day of week. Geographic conditioning supplies signal that the image stream alone cannot capture and is the primary source of the ranking improvement. Our contributions are as follows.

\begin{itemize}[leftmargin=*]
\item \textbf{Location-conditioned probabilistic crash risk from satellite imagery.} We condition a Beta-distribution risk estimator on geographic locations and systematically compare four location encodings, identifying the pretrained GeoCLIP encoder as the most effective.

\vspace{.5mm}
\item \textbf{Cross-region generalization evaluation.}
On nine held-out U.S. cities drawn from different states and later years, STARR achieves a lower Brier score than BetaRisk~\cite{elallaf2026betarisk} in six cities, the prior state-of-the-art. We analyze the cases where transfer is weaker, most notably in California.

\vspace{.5mm}
\item \textbf{Factorized analysis of image, location, and time.}
A factorial ablation (image, image+location, image+time, image+location+time), a global temporal prior baseline, and classical statistical baselines operating on location and time without imagery together establish that location conditioning is the dominant source of ranking improvement, while the shared temporal cycle contributes much of the Brier reduction.
\end{itemize}
\section{Related Work}
\label{sec:background}
\vspace{-.5mm}

\subsection{Crash Risk Estimation from Remote Sensing}
\vspace{-1mm}
Proactive crash risk estimation has traditionally relied on historical crash records, road surveys, and traffic volume measurements~\cite{worldbank2020roadsafety,afghari2019road}. These data are expensive to collect and maintain, concentrating safety analysis in well-instrumented urban corridors while leaving vast stretches of the road network unassessed~\cite{funding2008highway,skaug2025road}. For instance, rural America, home to just 19\% of the U.S.\ population~\cite{census2016rural,ghsa2022rural}, accounts for 40\% of all traffic fatalities~\cite{nhtsa2024rural,nhtsa2023rural}, with a per-mile fatality rate nearly double that of urban roads~\cite{nhtsa2017rural}. 
Small cities have a per-capita fatality rate 4.5 times higher than in metropolitan areas~\cite{trip2019rural}. Yet these communities are those least likely to have the crash records, sensor infrastructure, and traffic counts that traditional methods require.

Satellite imagery has emerged as a scalable alternative. He~et~al.~\cite{he2021inferring} combine overhead imagery with GPS trajectory data to produce accident risk maps, demonstrating that visual features carry predictive signal for crash outcomes. However, their method requires dense probe-vehicle GPS traces, limiting its applicability to regions with extensive fleet coverage. Liang~et~al.~\cite{liang2024unveiling} remove this dependency by introducing a multi-scale satellite cross-matching (MSCM) framework that estimates crash risk from satellite imagery alone. Both approaches are deterministic and produce a single risk score per location, without uncertainty estimates or geographic context beyond what is visible in the image.

\vspace{-1mm}
\subsection{Probabilistic Risk Models}
\vspace{-1mm}
Elallaf~et~al.~\cite{elallaf2026betarisk} introduce BetaRisk, which reframes crash risk estimation as a distribution learning problem. Rather than predicting a single risk score, the model outputs a Beta distribution over crash probability, trained via a Wasserstein-2 surrogate loss with an auxiliary binary classification head. This formulation yields well-calibrated predictions whose distribution shape communicates model confidence, addressing the well-documented tendency of modern neural networks toward overconfident predictions~\cite{guo2017calibration,han2024improving}. BetaRisk advances beyond deterministic alternatives but relies on visual appearance alone, so visually similar locations in different geographic contexts receive identical predictions. STARR extends BetaRisk by conditioning the Beta distribution on pretrained geographic embeddings and a shared cyclic temporal prior while preserving the probabilistic framework.

\vspace{-1mm}
\subsection{Spatiotemporal Modeling in Traffic Safety}
\vspace{-1mm}
The transportation safety literature has long modeled crash risk as a function of location and time~\cite{xu2015development,hauer1992empirical,hauer2002estimating}, using hotspot analysis~\cite{cheng2005hotspot}, Poisson and negative binomial regression on roadway attributes and temporal covariates~\cite{miaou1994poisson}, Bayesian hierarchical models for spatial and temporal correlation~\cite{aguero2006spatial}, and kernel density estimation over georeferenced crash records~\cite{xie2008kde}. These approaches require extensive ground-collected crash records and traffic counts at each location and cannot generalize to locations without prior data~\cite{worldbank2020roadsafety,afghari2019road}. Satellite-based approaches infer risk from visual and geographic context without per-location crash history, enabling assessment in data-sparse regions. We include several of these classical models as baselines operating on location and time features and find them substantially weaker than STARR.

\vspace{-1mm}
\subsection{Geographic and Temporal Conditioning}
\vspace{-1mm}
Pretrained location encoders have emerged as a way to inject geographic knowledge into vision models~\cite{vivanco2023geoclip,klemmer2025satclip,herzog2026olmoearth}. GeoCLIP~\cite{vivanco2023geoclip} aligns locations with ground-level imagery through contrastive learning, producing embeddings where geographically similar locations cluster together. SatCLIP~\cite{klemmer2025satclip} takes a similar approach but aligns with satellite imagery. Contrastive cross-modal pretraining has proven effective for transferring knowledge across modalities in data-limited settings~\cite{liang2021contrastive}, and probabilistic variants of contrastive encoders can additionally expose uncertainty~\cite{elallaf2026medprobclip}. Cyclic sinusoidal encodings of time are widely used to represent periodic temporal signals~\cite{kazemi2019time2vec}. STARR combines pretrained geographic embeddings and a cyclic temporal prior with a Beta-distribution output for roadway crash risk estimation from satellite imagery.
\vspace{-1.mm}
\section{Method}
\label{sec:method}
\vspace{-1.mm}

\begin{figure}[!tb]
    \centering
    \includegraphics[width=0.875\linewidth]{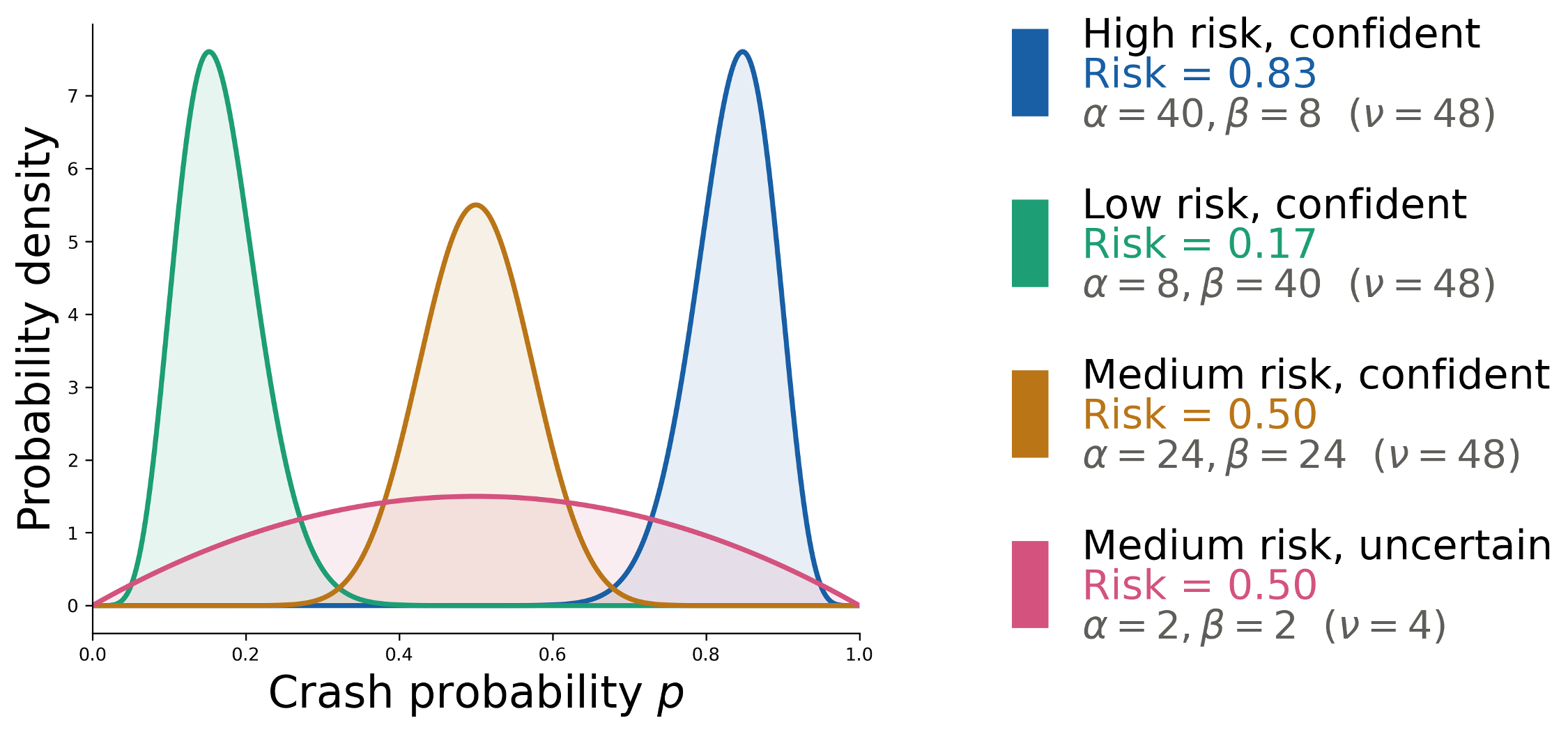}
    \vspace{-2.75mm}
    \caption{Beta distributions illustrating the probabilistic output.
    }
    \label{fig:beta-concentration}
    \vspace{-2.mm}
\end{figure}

\subsection{Problem Setup}
\label{sec:problem-setup}
\vspace{-1mm}
We formulate crash risk estimation as a conditional distribution learning problem. Each query consists of a satellite image $\mathbf{x} \in \mathbb{R}^{H \times W \times 3}$ centered at a geographic coordinate $\mathbf{l} = (\text{lat}, \text{lon})$ and a time $\mathbf{t} = (h, d)$ specifying hour of day $h \in [0, 24)$ and day of week $d \in \{1, \ldots, 7\}$. The model $f_\theta$ predicts the parameters of a Beta distribution over crash probability:
\vspace{-2mm}
\begin{equation}
(\alpha, \beta) = f_\theta(\mathbf{x}, \mathbf{l}, \mathbf{t}), \quad p \sim \text{Beta}(\alpha, \beta).
\label{eq:beta-output}
\vspace{-2mm}
\end{equation}
The predicted risk is the mean $\mu = \alpha / (\alpha + \beta)$ and the uncertainty is the concentration $\nu = \alpha + \beta$, where larger $\nu$ yields a sharply peaked, confident prediction and smaller $\nu$ a broader one reflecting ambiguous evidence or sparse local history. \textbf{Figure~\ref{fig:beta-concentration}} illustrates this, including two cases at the same mean ($\mu = 0.50$) but differing confidence.

A location is labeled \emph{positive} if it is associated with at least one fatal crash, and \emph{negative} otherwise~\cite{liang2024unveiling}. Each positive carries the timestamp of the crash, which we use for temporal conditioning. 
We assign a query time drawn independently from a uniform distribution over the $24\times7$ hour-of-day$\times$day-of-week grid to each negative samples. Because positive timestamps follow the empirical crash-time distribution while negative timestamps are uniform, the temporal input partly encodes the class-level difference between these distributions. We therefore treat the temporal component as a shared global prior over the weekly cycle rather than an estimate of location-specific risk at an arbitrary query time. Given these binary labels, each sample is supervised by a target Beta distribution under a compound objective (detailed in \textbf{Section~\ref{sec:training}}).

The predicted mean is a risk score of fatal-crash occurrence \emph{under this labeling regime}. It reflects the combined influence of intrinsic roadway and environmental factors 
together with historical exposure patterns correlated with the visual and geographic features. It should not be interpreted as an intrinsic risk adjusted for traffic volume, nor as a crash rate per vehicle-mile, both of which require exposure data unavailable at the scale of satellite-based analysis. Our calibration metrics (Brier score and ECE) evaluate this mean. The concentration $\nu$ is shaped by the target construction, and we assess its usefulness through selective prediction rather than distributional calibration.

\subsection{Architecture}
\label{sec:architecture}
\begin{figure}[!tb]
    \centering
    \includegraphics[width=.9\linewidth]{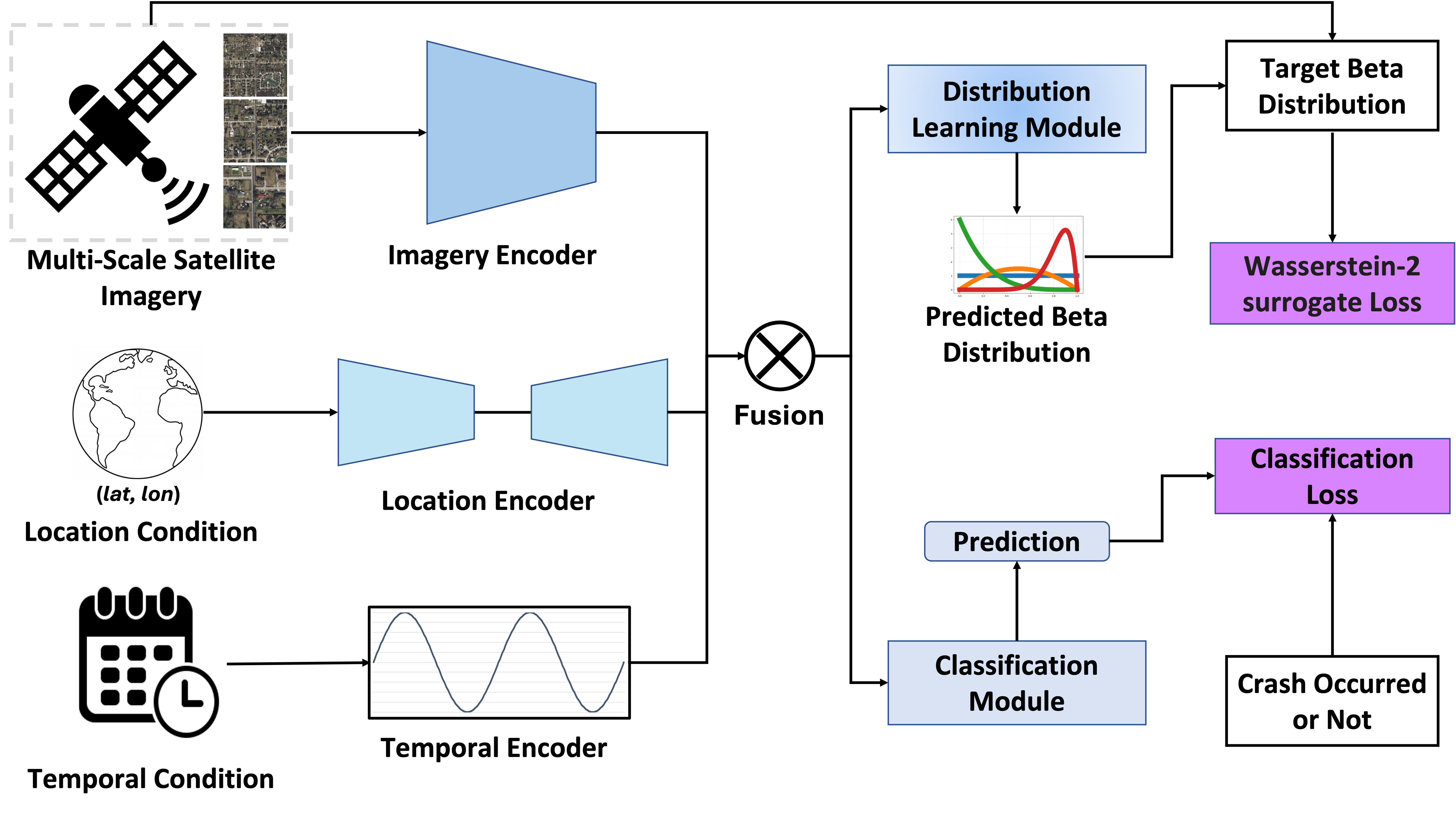}
    \vspace{-3.mm}
    \caption{STARR architecture. Three input streams (image, location, time) are encoded and concatenated before being routed to two output heads for distribution and classification learning.}
    \vspace{-2.5mm}
    \label{fig:architecture}
\end{figure}

\vspace{-1mm}
STARR processes a query through three parallel streams that are combined before the Beta head (\textbf{Figure~\ref{fig:architecture}}). The image stream uses a ResNet-50 backbone pretrained with the MSCM self-supervised objective~\cite{liang2024unveiling}, producing a $d$-dimensional visual feature vector $\mathbf{h}_v$. The location stream encodes the geographic coordinate $\mathbf{l}$ into a $d$-dimensional embedding $\mathbf{h}_l$. The temporal stream encodes $\mathbf{t}$ into a $d$-dimensional embedding $\mathbf{h}_t$ via the cyclic encoding. The three streams are concatenated, $\mathbf{h} = [\mathbf{h}_v; \mathbf{h}_l; \mathbf{h}_t]$, and the combined representation is passed through a two-layer MLP head that produces $(\alpha, \beta)$ via a softplus output activation.

\subsection{Location Conditioning}
\label{sec:loc-conditioning}
\vspace{-1mm}
The location stream maps a geographic coordinate $\mathbf{l} = (\text{lat}, \text{lon})$ to a $d$-dimensional embedding $\mathbf{h}_l$ that is concatenated with the image and temporal features before the prediction head. The central design choice is how to encode the raw coordinate into a representation that supplies useful geographic signal. We consider four encodings spanning a range of representational complexity and evaluate them empirically. \textit{Norm2} normalizes raw latitude and longitude to $[0, 1]^2$. \textit{Sinusoidal positional encoding (PE)} applies multi-frequency sinusoidal projection, producing a continuous representation that preserves spatial smoothness. \textit{GeoCLIP} is a pretrained location encoder trained contrastively against ground-level imagery, embedding coordinates into a semantic geographic space. \textit{SatCLIP} is an analogous encoder trained against satellite imagery.

\subsection{Temporal Prior}
\label{sec:temp-conditioning}
\vspace{-1mm}
We encode the query time using cyclic sinusoidal features. Hour of day is mapped to $(\sin(2\pi h / 24), \cos(2\pi h / 24))$ and day of week to $(\sin(2\pi d / 7), \cos(2\pi d / 7))$, yielding a four-dimensional vector. Using both sine and cosine places each time at a unique point on the unit circle, preserving cyclic continuity (e.g., hour 23 is adjacent to hour 0). The vector is projected through a two-layer MLP and concatenated with the image and location features. Consistent with the labeling regime in \textbf{Section~\ref{sec:problem-setup}}, this stream serves as a shared prior over the daily and weekly crash cycle. We define three configurations to isolate each axis, \textbf{T1} (hour of day only), \textbf{T2} (day of week only), and \textbf{T3} (both).

\subsection{Training Objective and Details}
\label{sec:training}
\vspace{-1mm}

\noindent\textbf{Target Beta generation.}
Following BetaRisk~\cite{elallaf2026betarisk}, each binary label is converted into a target Beta distribution via random-crop augmentation. Negatives receive a fixed low-risk, high-certainty target, and positives receive a high-risk target whose mean and concentration scale with the crop's centrality and relative size. This turns augmentation into continuous risk-and-uncertainty supervision. The full procedure is given in the supplementary material.

\vspace{1mm}
\noindent\textbf{Objective.}
We train with a compound objective. The primary term is a Wasserstein-2 surrogate loss $\mathcal{L}_{W^2}$ matching the predicted Beta to the target Beta. An auxiliary binary cross-entropy term $\mathcal{L}_{\text{BCE}}$ on $\mu$ stabilizes early training and prevents degenerate shapes. The total loss is
\vspace{-2mm}
\begin{equation}
\mathcal{L} = \lambda_1 \mathcal{L}_{W^2} + \lambda_2 \mathcal{L}_{\text{BCE}}, \quad \lambda_1 = 5,\; \lambda_2 = 1.
\label{eq:compound-loss}
\vspace{-1mm}
\end{equation}

\noindent\textbf{Optimization.}
We train all models to convergence with Adam, learning rate $1\mathrm{e}^{-4}$, batch size 64, and input resolution $128 \times 128$. The MSCM-pretrained ResNet-50 backbone is fine-tuned end-to-end. For each configuration, head dropout is swept over $\{0.0, 0.1, 0.3, 0.5, 0.7\}$ and the value minimizing validation Brier is selected for test reporting, with checkpoint selection using the composite criterion $(-\text{Val Brier}, +\text{Val RiskCorr})$. Key models (BetaRisk, STARR\textsubscript{Loc}, STARR\textsubscript{Time}, STARR\textsubscript{Full}) are trained with three independent random seeds, and we report mean$\pm$std. The location and temporal streams add negligible inference cost relative to the ResNet-50 backbone. Location requires a single lookup of precomputed GeoCLIP features, and time requires a four-dimensional cyclic projection, together totaling well under 1\% of the forward-pass FLOPs.
\vspace{-1.mm}
\section{Experiments}
\label{sec:experiments}
\vspace{-1.5mm}

\subsection{Experimental Setup}
\label{sec:setup}
\vspace{-1.5mm}
\noindent\textbf{Dataset.}
Following BetaRisk, we train and evaluate the method on the MSCM dataset~\cite{liang2024unveiling}, which contains 80,276 georeferenced locations across four Texas metropolitan areas (Dallas/Fort Worth, Houston, Corpus Christi, and San Antonio-Austin metroplex) with paired multi-scale satellite imagery. Of these, 16,451 locations are associated with at least one fatal crash between 2010 and 2020 and serve as positives; the remaining 63,825 serve as negatives.

To assess geographic and temporal generalization, we evaluate on held-out locations from 9 additional U.S.\ cities spanning different states and climates, namely, Jacksonville (JAX), Lexington (LEX), Nashville (NASH), New Orleans (NOLA), Oklahoma City (OKC), Tucson (TUS), Tuscaloosa (TUSCA), San Diego (SD), and St.\ Louis (STL).
These cities lie hundreds to over a thousand miles from the MSCM training metros, exhibit substantial distribution shift (Proxy A-Distance $=2.0$, Mahalanobis ratios $6.7\times$ to $10.6\times$), and use 2021-2024 FARS records, outside the 2010-2020 window of the MSCM training data. None of these cities were seen during training.

\begin{figure}[!tb]
    \centering
    \includegraphics[width=0.81\linewidth]{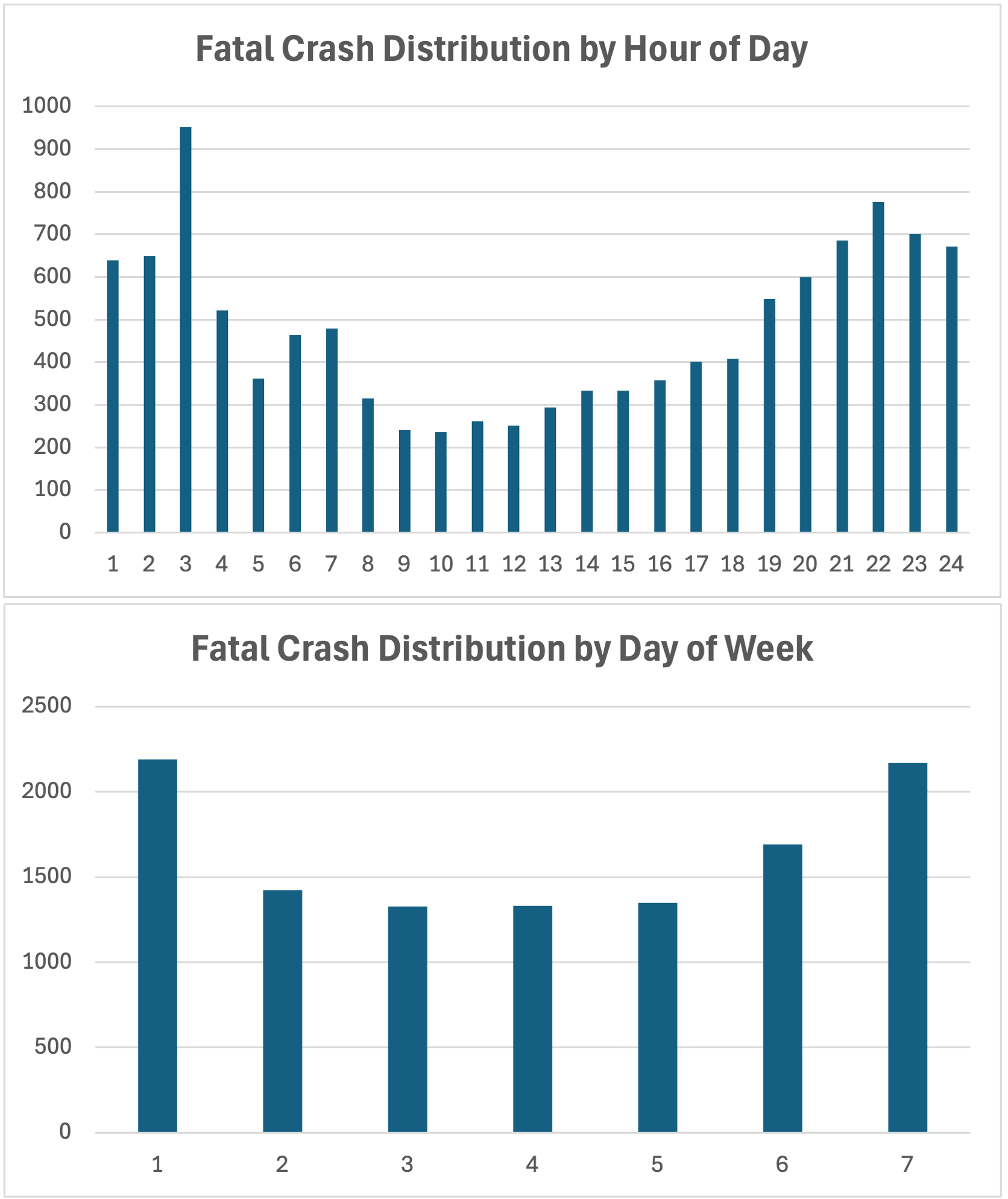}
    \vspace{-2.25mm}
    \caption{Distribution of fatal crashes in MSCM~\cite{liang2024unveiling} by hour of day (top) and day of week (bottom; 1: Sunday, 7: Saturday).}
    \vspace{-3.05mm}
    \label{fig:crash_statistic}
\end{figure}

\vspace{.75mm}
\noindent\textbf{Crash Temporal Distribution.}
\textbf{Figure~\ref{fig:crash_statistic}} shows the temporal distribution of fatal crashes in the MSCM dataset. Hourly counts peak at 3\,AM (roughly 4$\times$ the mid-morning trough),
reflecting fatigue, impaired driving, and reduced visibility. Weekend counts are over 60\% higher than midweek days, consistent with recreational driving patterns.

\vspace{.75mm}
\noindent\textbf{Evaluation Metrics.}
We report six metrics spanning calibration, ranking, and classification. \textbf{Brier score} is the primary metric (a proper scoring rule that jointly rewards calibration and discrimination). \textbf{AUC} measures ranking quality. \textbf{ECE} summarizes calibration error. Brier and ECE evaluate the predicted mean (\textbf{Section~\ref{sec:problem-setup}}). \textbf{Selective AUSC} evaluates whether predictive uncertainty correctly identifies reliable predictions. \textbf{F1} and \textbf{Recall} at the 0.5 threshold are reported for comparability with prior work, though both are affected by label noise inherent in sparse fatal-crash records. Proper scoring rules such as Brier partially absorb this noise through the distribution-matching objective.

\vspace{.75mm}
\noindent\textbf{Baselines and Model Variants.}
We compare against the following baselines.
\begin{itemize}[leftmargin=*,itemsep=1pt]

\vspace{.5mm}\item \textbf{MSCM-MS}~\cite{liang2024unveiling}, a deterministic vision-only classifier. We use their pre-trained checkpoint and re-evaluate it on our test set and held-out cities.

\vspace{.5mm}\item \textbf{BetaRisk}~\cite{elallaf2026betarisk}, a probabilistic image-only Beta model (no location or time).

\vspace{.5mm}\item \textbf{Classical statistical models} operating on location and/or time features (KDE, logistic regression, histogram gradient boosting, and a $24\times7$ empirical temporal lookup).
\end{itemize}

\vspace{.5mm}\noindent We also evaluate the full factorial of STARR variants, \textbf{STARR\textsubscript{Loc}} (image + location), \textbf{STARR\textsubscript{Time}} (image + time), and \textbf{STARR\textsubscript{Full}} (image + location + time). Finally, a \textbf{global temporal-prior baseline} freezes STARR\textsubscript{Loc} scores and fuses them with a smoothed empirical hour-of-day $\times$ day-of-week prior estimated on the training set, testing whether the learned temporal stream captures more than a shared cycle. BetaRisk and STARR are trained with three independent seeds, and we report mean$\pm$std.

\begin{table*}[!tb]
\centering
\caption{Comparison on the MSCM test set (3-seed mean$\pm$std). Loc and Time columns indicate location and temporal conditioning.}
\vspace{-2.75mm}
\label{tab:main-results}
\setlength{\tabcolsep}{5.5pt}
\footnotesize
\begin{tabular}{lccccccccc}
\toprule
Model & Prob. & Loc & Time & Brier $\downarrow$ & AUC $\uparrow$ & ECE $\downarrow$ & AUSC $\downarrow$ & F1 $\uparrow$ & Recall $\uparrow$ \\
\midrule
MSCM-MS~\cite{liang2024unveiling} & & & & 0.1296 & 0.8572 & 0.1075 & 0.0498 & 0.5409 & 0.4521 \\

BetaRisk~\cite{elallaf2026betarisk} & \checkmark & & & 0.1171±0.0026  & 0.8578±0.0049 & \textbf{0.0511±0.0092} & 0.0439±0.0007 & 0.5587±0.0172 & 0.5290±0.0470 \\

STARR\textsubscript{Loc} & \checkmark & \checkmark & & 0.1157±0.0025 & 0.8687±0.0057 & 0.0657±0.0091 & 0.0437±0.0031 & 0.5882±0.0138 & \textbf{0.5880±0.0318} \\

STARR\textsubscript{Time} & \checkmark & & \checkmark & 0.1164±0.0027 & 0.8576±0.0076 & 0.0528±0.0110 & 0.0436±0.0028 & 0.5545±0.0214 & 0.5175±0.0435 \\
STARR\textsubscript{Full} & \checkmark & \checkmark & \checkmark & \textbf{0.1118±0.0026} & \textbf{0.8743±0.0017} & 0.0556±0.0154 & \textbf{0.0403±0.0014} & \textbf{0.5938±0.0159} & 0.5799±0.0504 \\
\bottomrule
\end{tabular}
\end{table*}

\begin{figure}[!tb]
    \centering
    \includegraphics[width=.995\linewidth]{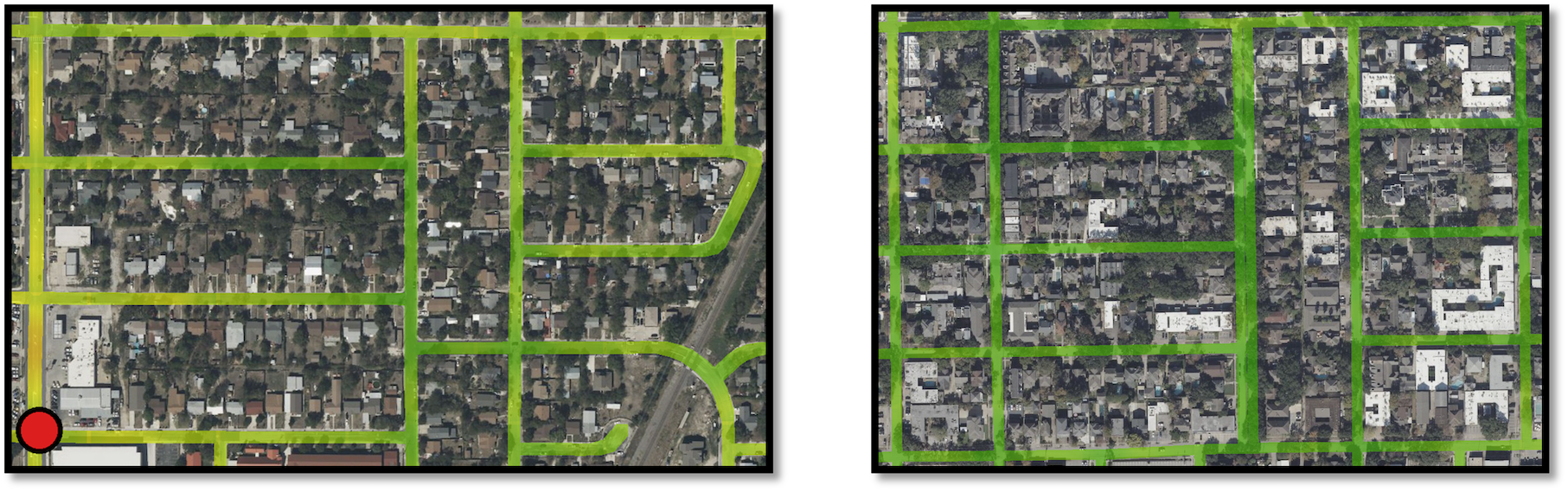}
    \vspace{-6.5mm}
    \caption{A residential block in San Antonio (left) and a visually comparable block in Houston (right), overlaid with STARR road-level risk predictions (green: low; yellow: elevated). The red dot marks a historical crash location. Despite visual similarity, the model assigns different risk profiles, illustrating that location conditioning supplies geographic signal beyond appearance.}
    \vspace{-3.5mm}
    \label{fig:visual-confound}
\end{figure}

\subsection{Main Results}
\label{sec:main-results}
\vspace{-1mm}
\textbf{Table~\ref{tab:main-results}} reports the comparison on the MSCM test set.
Among the trained models, STARR\textsubscript{Full} achieves the best Brier score ($0.1118$), AUC ($0.8743$), and selective AUSC ($0.0403$). 
The two conditioning streams contribute differently. Location conditioning accounts for most of the ranking improvement (STARR\textsubscript{Loc} raises AUC from $0.8578$ to $0.8687$), while its Brier reduction alone is small ($0.1171$ to $0.1157$). Combining location with the temporal stream yields most of the Brier reduction.
This pattern is consistent with the temporal component acting as a shared prior, since a common daily and weekly cycle shifts predicted probabilities toward the observed base rates without altering how locations rank against one another.
Supporting this reading, the global temporal-prior baseline reaches a lower Brier score than STARR\textsubscript{Full} ($0.1092\pm0.0013$ versus $0.1118$) with slightly lower AUC ($0.8710\pm0.0024$ versus $0.8743$), as analyzed in \textbf{Section~\ref{sec:temporal-interpretation}}.

The gains are not obtained at the expense of the uncertainty signal. Selective AUSC improves, 
so the models remain useful for uncertainty-aware decision making. The mild ECE increase relative to BetaRisk reflects a small shift within a calibration profile shared by the probabilistic models (ECE 0.051 to 0.066), all of which are better calibrated than MSCM-MS (ECE 0.1075). Post-hoc temperature scaling recovers ECE to BetaRisk's level while preserving the Brier and AUC advantages (\textbf{supplementary Section~\ref{sec:supp_temperature}}).

\begin{figure*}[!tb]
    \centering
    \begin{subfigure}{\linewidth}
        \includegraphics[width=.95\linewidth]{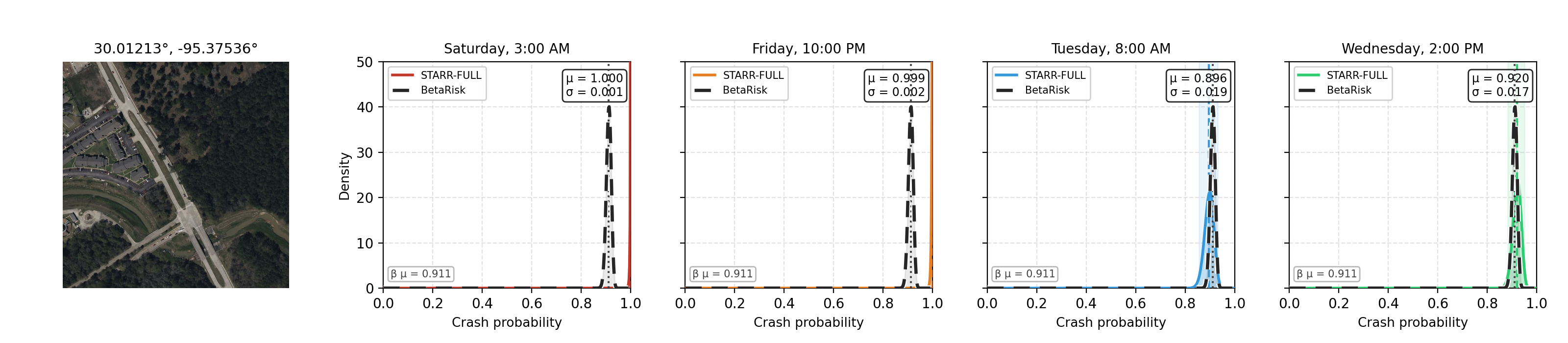}\vspace{-2.25mm}
        \caption{High-risk interchange, recorded crash at Saturday 2:30\,AM. STARR's Saturday 3\,AM risk score ($\mu = 1.00$) is consistent with the recorded crash time.
        }
        \vspace{-.75mm}
        \label{fig:temp-high-risk}
    \end{subfigure}

    \begin{subfigure}{\linewidth}
        \includegraphics[width=.95\linewidth]{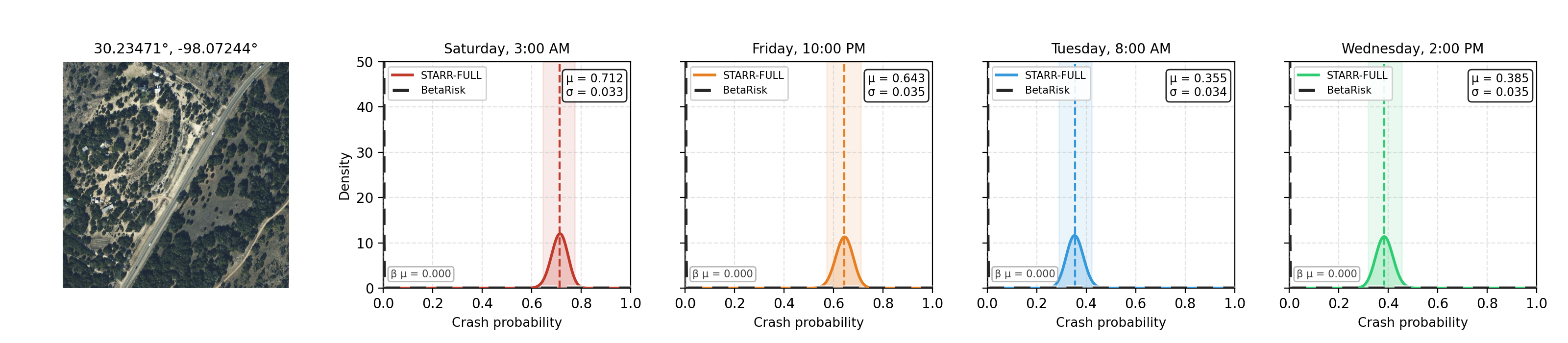}\vspace{-2.25mm}
        \caption{Rural Texas Hill Country location, recorded crash at Sunday 12:20\,AM. BetaRisk predicts essentially zero risk ($\mu = 0.00$); STARR assigns elevated risk at late-night weekend hours.
        }
        \label{fig:temp-hidden-risk}
    \end{subfigure}

    \vspace{-1.5mm}
    \caption{STARR\textsubscript{Full} Beta distributions (colored) versus BetaRisk (black dashed) at four query times for the same locations. 
    }
    \label{fig:temporal-variation_short}
    \vspace{-3.75mm}
\end{figure*}

\textbf{Figure~\ref{fig:visual-confound}} illustrates that two visually matched residential blocks in different cities receive substantially different risk predictions, consistent with the location embedding contributing non-visual geographic signal.
\textbf{Figure~\ref{fig:temporal-variation_short}} shows how the shared temporal prior modulates STARR\textsubscript{Full}'s risk scores at the same location across query times, whereas BetaRisk produces a single static distribution for a given image. These examples are illustrative; \textbf{Section~\ref{sec:temporal-interpretation}} quantifies how much of this modulation is location-specific (see also \textbf{supplementary Section~\ref{sec:supp_temporal_case_studies}}).

\begin{table*}[!tb]
\centering
\caption{Classical and single-modality baselines on the MSCM test set. KDE uses raw latitude/longitude; all other location-aware models use GeoCLIP embeddings. $24\times7$ Lookup is an empirical hour-of-day $\times$ day-of-week prior with Platt scaling. Logistic = $\ell_2$-regularized logistic regression; HGB = histogram gradient boosting.}
\vspace{-2mm}
\label{tab:classical}
\setlength{\tabcolsep}{7.15pt}
\footnotesize
\begin{tabular}{lccccccccc}
\toprule
Model & Loc & Time & Brier $\downarrow$ & AUC $\uparrow$ & ECE $\downarrow$ & AUSC $\downarrow$ & F1 $\uparrow$ & Recall $\uparrow$ \\
\midrule
KDE & \checkmark & & 0.1521±0.0000 & 0.6640±0.0000 & 0.0112±0.0000 & 0.0982±0.0000 & 0.0000±0.0000 & 0.0000±0.0000 \\
Logistic & \checkmark & & 0.1518±0.0000 & 0.6635±0.0000 & 0.0175±0.0000 & 0.1018±0.0000 & 0.0231±0.0000 & 0.0118±0.0000 \\
HGB & \checkmark & & 0.1487±0.0003 & 0.6822±0.0018 & 0.0150±0.0017 & 0.0971±0.0008 & 0.0608±0.0031 & 0.0321±0.0017 \\

24$\times$7 Lookup & & \checkmark & 0.1564 & 0.6085 & \textbf{0.0070} & 0.1296 & 0.0000 & 0.0000\\
Logistic & \checkmark & \checkmark & 0.1487±0.0003 & 0.6830±0.0015 & 0.0209±0.0011 & 0.0974±0.0004 &  0.1061±0.0043 & 0.0584±0.0026 \\
HGB & \checkmark & \checkmark & \textbf{0.1449±0.0004} & \textbf{0.7010±0.0010} &  0.0129±0.0025 & \textbf{0.0931±0.0006} & \textbf{0.1631±0.0216} & \textbf{0.0944±0.0141}\\
\bottomrule
\end{tabular}
\vspace{-2.5mm}
\end{table*}

\vspace{-.5mm}
\subsection{Classical and Single-Modality Baselines}
\vspace{-1mm}
\label{sec:classical}
\textbf{Table~\ref{tab:classical}} compares STARR against classical statistical models that operate on location features, time features, or both.
We include kernel density estimation (KDE) on raw coordinates, $\ell_2$-regularized logistic regression, histogram-based gradient boosting (HGB), and a simple $24\times7$ empirical temporal lookup with Platt scaling.
When location features are required, the classical models use the same GeoCLIP embeddings available to STARR (except KDE, which uses raw latitude/longitude).
The strongest classical model (HGB with location + time) reaches only $0.1449$ Brier and $0.7010$ AUC, substantially worse than STARR\textsubscript{Loc} ($0.1157$ Brier, $0.8687$ AUC) and STARR\textsubscript{Full} ($0.1118$ Brier, $0.8743$ AUC).
Time-only and location-only classical baselines are weaker still.
These results indicate that STARR's gains are not explained by the availability of location or time covariates alone, and that the satellite image representation combined with location embeddings carries most of the predictive signal.
Explicit road-network topology (graph neural networks or road transformers) is a complementary direction that we leave to future work.

\begin{table*}[!tb]
\centering
\caption{Held-out evaluation on nine U.S.\ cities (2021-2024 FARS positives). Geo.\ Shift reports the Mahalanobis ratio relative to the Texas training distribution.
STARR\textsubscript{Full} achieves a lower Brier score than BetaRisk in six of nine cities.
Full multi-model results (including STARR\textsubscript{Loc}, STARR\textsubscript{Time}, and additional California and Florida cities) appear in the supplementary material.}
\vspace{-2.mm}
\label{tab:holdout}
\setlength{\tabcolsep}{5.5pt}
\footnotesize
\begin{tabular}{lcccccccc}
\toprule
Metro & Geo. Shift & Model & Brier $\downarrow$ & AUC $\uparrow$ & ECE $\downarrow$ & AUSC $\downarrow$ & F1 $\uparrow$ & Recall $\uparrow$ \\

\midrule
\multirow{3}{*}{JAX} & \multirow{3}{*}{7.68$\times$} & MSCM-MS & 0.1542 & 0.7777 & 0.1284 & 0.0876 & 0.4858 & 0.4304 \\
 &  & BetaRisk & \textbf{0.1416±0.0213} & \textbf{0.7779±0.0694} & \textbf{0.0856±0.0460} & \textbf{0.0781±0.0315} & 0.4558±0.0317 & 0.4191±0.0837 \\
 &  & STARR\textsubscript{Full} & 0.1505±0.0304 & 0.7764±0.0396 & 0.1010±0.0629 & 0.0828±0.0243 & \textbf{0.4808±0.0532} & \textbf{0.4872±0.1075} \\

\midrule
\multirow{3}{*}{LEX} & \multirow{3}{*}{10.61$\times$} & MSCM-MS & 0.1816 & 0.7217 & 0.1700 & 0.1070 & 0.3158 & 0.2452 \\
 &  & BetaRisk & 0.1476±0.0218 & 0.7566±0.0536 & 0.0809±0.0415 & 0.0847±0.0227 & \textbf{0.4161±0.0392} & \textbf{0.3654±0.0240} \\
&  & STARR\textsubscript{Full} & \textbf{0.1435±0.0092} & \textbf{0.7776±0.0255} & \textbf{0.0749±0.0064} & \textbf{0.0707±0.0109} & 0.4053±0.0578 & 0.3397±0.0547 \\

\midrule
\multirow{3}{*}{NASH} & \multirow{3}{*}{9.52$\times$} & MSCM-MS & 0.1723 & \textbf{0.7863} & 0.1552 & 0.0782 & 0.3599 & 0.2919 \\
&  & BetaRisk & 0.1468±0.0174 & 0.7710±0.0513 & 0.0742±0.0444 & 0.0783±0.0215 & \textbf{0.4154±0.0122} & \textbf{0.3690±0.0279} \\
&  & STARR\textsubscript{Full} & \textbf{0.1395±0.0111} & 0.7859±0.0329 & \textbf{0.0505±0.0130} & \textbf{0.0626±0.0094} & 0.4043±0.0770 & 0.3413±0.0761 \\

\midrule
\multirow{3}{*}{NOLA} & \multirow{3}{*}{6.70$\times$} & MSCM-MS & 0.1823 & 0.7202 & 0.1588 & 0.1089 & 0.4006 & 0.3602 \\
 &  & BetaRisk & 0.1489±0.0086 & 0.7884±0.0150 & 0.0806±0.0163 & 0.0686±0.0057 & 0.4197±0.0304 & 0.4185±0.0392 \\
 &  & STARR\textsubscript{Full} & \textbf{0.1410±0.0131} & \textbf{0.8121±0.0253} & \textbf{0.0687±0.0215} & \textbf{0.0627±0.0118} & \textbf{0.4788±0.0603} & \textbf{0.4785±0.0757} \\

\midrule
\multirow{3}{*}{OKC} & \multirow{3}{*}{6.74$\times$} & MSCM-MS & 0.1678 & 0.7844 & 0.1471  & 0.0793 & 0.4092 & 0.3440\\
& & BetaRisk & 0.1603±0.0199 & 0.7617±0.0155 & 0.0979±0.0403 & 0.0837±0.0167 & \textbf{0.4334±0.0362} & \textbf{0.4513±0.0775}\\
& & {STARR\textsubscript{Full}} & \textbf{0.1463±0.0058} & \textbf{0.7765±0.0174} & \textbf{0.0734±0.0103} & \textbf{0.0680±0.0076} & 0.3596±0.0745 & 0.3026±0.1110 \\

\midrule
\multirow{3}{*}{TUSCA} & \multirow{3}{*}{7.95$\times$} & MSCM-MS & 0.1901 & 0.7183 & 0.1849 & 0.1023 & 0.2735 & 0.1928 \\
 &  & BetaRisk & 0.1736±0.0148 & 0.6368±0.0512 & \textbf{0.1140±0.0267} & 0.1306±0.0209 & \textbf{0.2213±0.0586} & \textbf{0.1667±0.0748} \\
 &  & STARR\textsubscript{Full} & \textbf{0.1654±0.0073} & \textbf{0.6866±0.0427} & 0.1233±0.0126 & \textbf{0.1062±0.0183} & 0.2034±0.0269 & 0.1345±0.0278 \\

\midrule
\multirow{3}{*}{TUS} & \multirow{3}{*}{8.24$\times$} & MSCM-MS & 0.1609 & 0.7818 & 0.1448 & 0.0799 & 0.4004 & 0.3100 \\
 &  & BetaRisk & \textbf{0.1390±0.0219} & 0.7940±0.0491 & \textbf{0.0677±0.0405} & \textbf{0.0659±0.0156} & 0.4383±0.0253 & 0.4012±0.0618 \\
 &  & STARR\textsubscript{Full} & 0.1498±0.0341 & \textbf{0.7989±0.0599} & 0.0821±0.0621 & 0.0697±0.0297 & \textbf{0.4671±0.0699} & \textbf{0.4886±0.0914} \\

\midrule
\multirow{3}{*}{SD} & \multirow{3}{*}{8.29$\times$} & MSCM-MS & 0.1755 & 0.7612 & 0.1495 & 0.0906 & 0.4372 & 0.4063 \\
 &  & BetaRisk & \textbf{0.1547±0.0105} & \textbf{0.8135±0.0200} & \textbf{0.1160±0.0269} & \textbf{0.0670±0.0088} & \textbf{0.5014±0.0223} & 0.6113±0.0111 \\
 &  & STARR\textsubscript{Full} & 0.1967±0.0142 & 0.7875±0.0473 & 0.1895±0.0103 & 0.1112±0.0141 & 0.4951±0.0587 & \textbf{0.7208±0.0882} \\

\midrule
\multirow{3}{*}{STL} & \multirow{3}{*}{9.38$\times$} & MSCM-MS & 0.1566 & 0.8033 & 0.1312 & 0.0711 & \textbf{0.4413} & 0.3738 \\
 &  & BetaRisk & 0.1395±0.0110 & 0.7950±0.0377 & 0.0629±0.0094 & 0.0616±0.0130 & 0.3406±0.0809 & 0.2816±0.1045 \\
 &  & STARR\textsubscript{Full} & \textbf{0.1336±0.0102} & \textbf{0.8204±0.0114} & \textbf{0.0537±0.0310} & \textbf{0.0523±0.0077} & 0.4208±0.0765 & \textbf{0.3857±0.1425} \\
\bottomrule

\end{tabular}
\vspace{-1.5mm}
\end{table*}

\vspace{-.5mm}
\subsection{Generalization to Unseen Cities}
\vspace{-1.mm}
\label{sec:exp-generalization}
\textbf{Table~\ref{tab:holdout}} evaluates MSCM-MS, BetaRisk, and STARR\textsubscript{Full} on 9 held-out U.S.\ cities that were never seen during training.
These cities span different states and climates, lie hundreds to over a thousand miles from the training metros, exhibit substantial distribution shift, and use crash records from years outside the MSCM training window.

STARR\textsubscript{Full} achieves a lower Brier score than BetaRisk in six of the nine cities (LEX, NASH, NOLA, OKC, TUSCA, and STL) and a higher Brier score in three (JAX, TUS, and SD).
Standard deviations overlap in several cities, so per-city differences should be read as directional rather than individually significant.
Because the largest losses occurred in Florida (JAX) and California (SD), we further evaluated additional cities from those two states, namely Los Angeles (LA) and San Jose (SJC) in California, and Miami (MIA) and Orlando (ORL) in Florida.
On the expanded set, BetaRisk remains stronger across the California cities, while the two methods are essentially tied in Florida (full results in the \textbf{supplementary Table~\ref{tab:holdout_full}}).

\begin{figure}
    \centering
    \includegraphics[width=.995\linewidth]{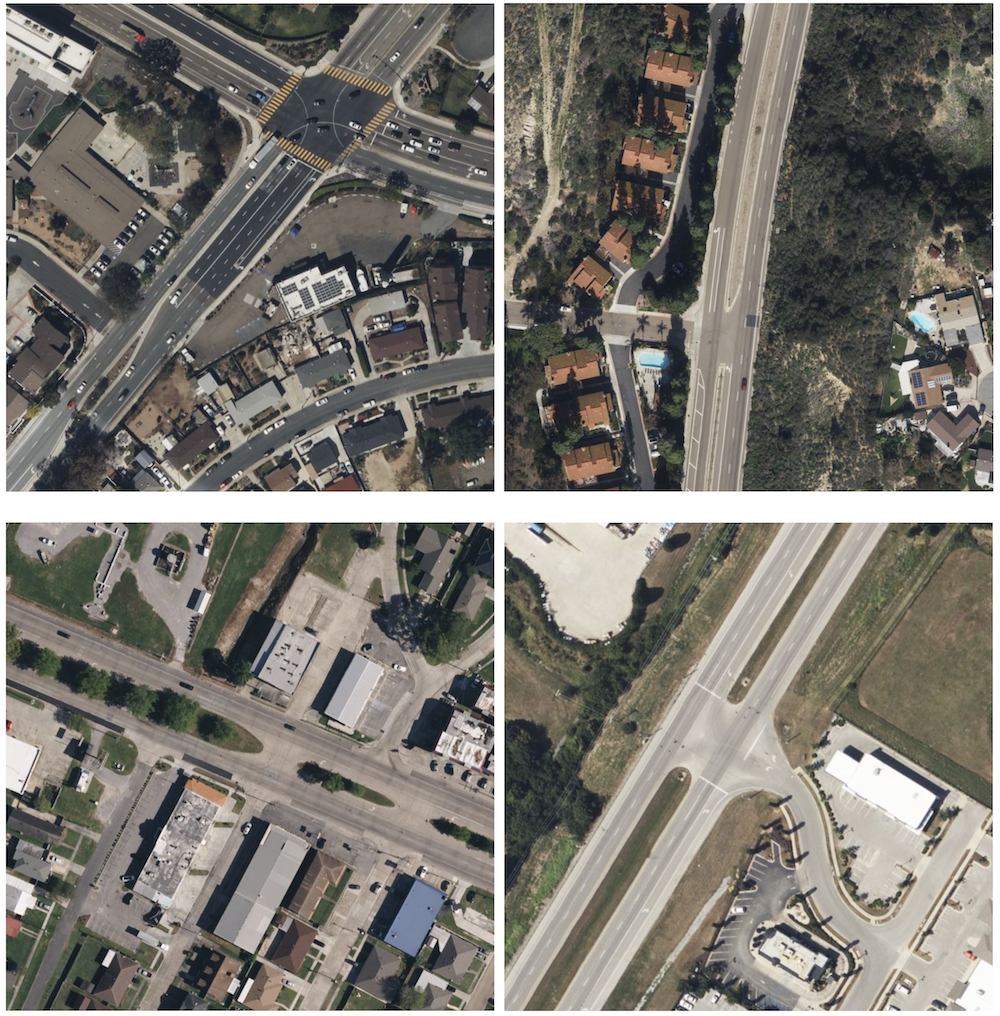}\vspace{-2.mm}
    \caption{Illustrative satellite crops showing visual differences between California and non-California cities. Top row: two scenes from San Diego. Bottom row: Lexington (left) and New Orleans (right). California imagery differs in vegetation type and density, roof materials, road markings, building density, and overall appearance from the Texas training distribution and from most other held-out metros. These differences may partially explain the weaker transfer observed on the California cities.}
    \vspace{-2.5mm}
    \label{fig:sat_diff}
\end{figure}

On the three California cities we evaluated (San Diego, San Jose, and Los Angeles), STARR\textsubscript{Full} underperforms BetaRisk.
Informal inspection of randomly sampled satellite imagery suggests that California scenes differ systematically in vegetation, road markings, building density, and overall visual appearance from the Texas training distribution and from most other held-out metros (see \textbf{Figure~\ref{fig:sat_diff}}).
This visual domain shift may partially explain the weaker transfer on the California subset; confirming the hypothesis and developing domain-adaptation strategies, such as semi-supervised feature alignment~\cite{zhang2021dynamic}, is left for future work.

Because none of these cities appear in training, the gains in the remaining regions 
is not by memorization of training-city identity.
Overall, conditioning improves robustness under geographic and temporal shift in most of the original held-out cities, although the advantage is region-dependent.
The held-out evaluations also use crash timestamps never observed during training, and we analyze temporal behavior on these cities in \textbf{Sections~\ref{sec:ablations}} and \textbf{\ref{sec:temporal-interpretation}}.

\vspace{-.5mm}
\subsection{Robustness Checks}
\label{sec:robustness}
\vspace{-1.25mm}
To probe sensitivity to nearby training positives, we re-evaluate the MSCM test set after removing locations whose nearest training positive lies within 500\,m (22\% of the original test set remains).
The relative ordering of the models is preserved and the gains of STARR\textsubscript{Loc} and STARR\textsubscript{Full} over BetaRisk remain (full numbers in the \textbf{supplementary Table~\ref{tab:supp-buffer500}}).
We also examine false-positive rates on test negatives that lie within 100\,m of a training positive; details are provided in the \textbf{supplementary Table~\ref{tab:supp-colocated}}.
These checks indicate that the main conclusions are not driven solely by immediate spatial proximity to training crash locations.

\subsection{Ablations}
\label{sec:ablations}
\vspace{-1mm}
\noindent\textbf{Location encoding.}
We evaluate four geographic encodings under late fusion (\textbf{Table~\ref{tab:location-ablation}}).
At $256\times256$, GeoCLIP achieves the best Brier score (0.1186), followed closely by sinusoidal PE (0.1192).
Raw coordinates (Norm2) recover almost no signal beyond the vision-only baseline.
SatCLIP sits between PE and GeoCLIP but does not outperform either, consistent with greater feature overlap between SatCLIP and the overhead image stream; GeoCLIP's ground-level alignment appears more complementary.
At the $128\times128$ resolution used throughout the main experiments, GeoCLIP again yields the best Brier and ECE, while PE yields slightly higher AUC.
We therefore adopt GeoCLIP with late fusion for STARR.

\begin{table}[!tb]
\centering
\caption{Ablation of location encoding under late fusion (single seed).}
\vspace{-2mm}
\label{tab:location-ablation}
\small
\setlength{\tabcolsep}{4.5pt}
\begin{tabular}{lccccc}
\toprule
Encoding & Resolution & Brier $\downarrow$ & AUC $\uparrow$ & ECE $\downarrow$ & AUSC $\downarrow$ \\
\midrule
Norm2   & $256\times256$ & 0.1296 & 0.8572 & 0.0968 & 0.0485 \\
PE      & $256\times256$ & 0.1192 & \textbf{0.8774} & 0.0815 & 0.0433 \\
SatCLIP & $256\times256$ & 0.1219 & 0.8724 & 0.0876 & 0.0448 \\
GeoCLIP & $256\times256$ & \textbf{0.1186} & 0.8758 & \textbf{0.0785} & \textbf{0.0419} \\
\midrule
PE      & $128\times128$ & 0.1177 & \textbf{0.8706} & 0.0707 & 0.0424 \\
\textbf{GeoCLIP} & $128\times128$ & \textbf{0.1163} & 0.8662 & \textbf{0.0615} & \textbf{0.0423} \\
\bottomrule
\end{tabular}
\vspace{-2mm}
\end{table}

\noindent\textbf{Temporal granularity.}
Under GeoCLIP location conditioning we compare hour-of-day only (T1), day-of-week only (T2), and both axes (T3).
\textbf{Table~\ref{tab:temporal-ablation}} shows that T3 obtains the best Brier score.
T1 yields the strongest ranking and selective-prediction metrics, consistent with the sharp late-night peak in the crash distribution, and T2 yields the best calibration.
The two axes capture complementary aspects of the shared cycle, and we use both in STARR\textsubscript{Full}.

\begin{table}[!tb]
\centering
\caption{Ablation of temporal granularity under GeoCLIP location conditioning (single seed).}
\vspace{-2mm}
\label{tab:temporal-ablation}
\small
\setlength{\tabcolsep}{4.5pt}
\begin{tabular}{lcccc}
\toprule
Configuration & Brier $\downarrow$ & AUC $\uparrow$ & ECE $\downarrow$ & AUSC $\downarrow$ \\
\midrule
T1 (hour-of-day) & 0.1165 & \textbf{0.8761} & 0.0747 & \textbf{0.0409} \\
T2 (day-of-week) & 0.1143 & 0.8681 & \textbf{0.0581} & 0.0417 \\
T3 (both axes)   & \textbf{0.1121} & 0.8746 & 0.0616 & 0.0410 \\
\bottomrule
\end{tabular}
\vspace{-2mm}
\end{table}

\noindent\textbf{Crash-time alignment.}
For each positive location, we hold the image and coordinate fixed, sweep the query time, and compute the percentile rank of the true crash time within that location's own sweep.
On the MSCM test set and the two held-out cities for which we computed temporal sweeps (Oklahoma City and Jacksonville), STARR\textsubscript{Full} yields mean ranks of 0.606, 0.565, and 0.595, respectively, all significantly above the chance level of 0.5.
Because these held-out timestamps were never observed during training, the above-chance ranks cannot be explained by memorization of training timestamps.
Details, including a location-specificity permutation test, appear in the \textbf{supplementary Section~\ref{sec:supp-alignment}}.

\subsection{Interpretation of the Temporal Component}
\label{sec:temporal-interpretation}
\vspace{-1mm}
The factorial ablation, the global temporal-prior baseline, and the crash-time analysis yield a consistent picture.
Location conditioning is the dominant source of ranking improvement.
The temporal stream ranks true crash times above chance, but the global temporal-prior baseline matches it on temporal ranking and attains comparable or lower Brier on the MSCM test set ($0.1092$ versus $0.1118$), Oklahoma City ($0.1469$ versus $0.1463$), and Jacksonville ($0.1397$ versus $0.1505$) (\textbf{supplementary Section~\ref{sec:supp-global-prior}}).
A permutation test further shows that the location-specific component of temporal alignment is small but reliable on the MSCM test set and largely disappears on the held-out cities.
This behavior is expected given the timestamp construction described in \textbf{Section~\ref{sec:problem-setup}}, under which time carries a class-level signal rather than location-specific exposure.
STARR is therefore best understood as producing location-conditioned risk estimates modulated by a shared temporal prior.
In practice, combining STARR\textsubscript{Loc} with an empirical temporal prior offers a simpler alternative with comparable performance.

\subsection{Limitations}
\vspace{-1mm}
The predicted Beta mean is a risk score of fatal-crash occurrence under the labeling and sampling regime used for training. It is not adjusted for traffic exposure and should not be read as an intrinsic risk or a crash rate per vehicle-mile, so predictions are most appropriately interpreted as relative prioritization scores.
Calibration metrics evaluate the predicted mean; calibration of the full Beta distribution, for example through interval coverage on a temporally held-out split, remains to be established.
Because negatives lack observed timestamps, the temporal component reflects a shared cycle; estimating location-specific temporal risk would require time-indexed negative observations.
The model is trained on four Texas metropolitan areas, and transfer is region-dependent, with consistent underperformance in California.
Geographic evaluation remains limited to U.S.\ urban and suburban contexts and does not yet address non-U.S.\ driving environments or sparse rural networks.
Modeling non-fatal injury crashes, which occur at higher frequency and exhibit different temporal patterns, would require a substantially different label distribution and is left for future work.
\vspace{-1mm}
\section{Conclusion}
\label{sec:conclusion}
\vspace{-1.5mm}
We presented STARR, a probabilistic crash risk model that conditions a Beta-distribution output on pretrained geographic embeddings in addition to satellite imagery, and incorporates a shared cyclic temporal prior. 
On the test split of the four Texas metropolitan areas represented in training, STARR reduces the Brier score from $0.1171$ to $0.1118$ and improves AUC from $0.8578$ to $0.8743$ relative to BetaRisk, while retaining an informative selective-prediction signal. 
Location conditioning accounts for most of the ranking improvement, and the temporal prior contributes much of the Brier reduction by capturing a shared daily and weekly cycle. 
On nine held-out U.S.\ cities with later-year crash records, STARR achieves a lower Brier score than BetaRisk in six, with weaker transfer in California. 
Classical statistical baselines operating on location and time without imagery are substantially weaker, indicating that satellite imagery combined with location embeddings carries most of the predictive signal.

Several directions follow from this work. 
Time-indexed negative observations would allow location-specific temporal risk to be estimated directly, and calibration of the full predictive distribution could be assessed on a temporally held-out split. 
Domain adaptation could address the visual gap observed in California. 
Finally, extending the model to dense per-pixel risk mapping over entire road networks would support continuous, network-wide safety assessment.

\section*{Acknowledgments}
Portions of this research utilized high-performance computing resources provided by the High Performance Computing Research Center at Texas A\&M University-San Antonio, led by Dr. Izzat Alsmadi. We gratefully acknowledge his support in facilitating access to these resources. 

{
    \small
    \bibliographystyle{ieeetr}    
    \bibliography{main}
}

\clearpage
\newpage
\setcounter{section}{0}
\setcounter{figure}{0}
\setcounter{table}{0}
\setcounter{algorithm}{0}
\renewcommand{\thesection}{S\arabic{section}}
\renewcommand{\thefigure}{S\arabic{figure}}
\renewcommand{\thetable}{S\arabic{table}}
\renewcommand{\thealgorithm}{S\arabic{algorithm}}

\section*{Supplementary}

\section{Target Beta Distributions Generation}
\vspace{-1.5mm}
\label{sec:beta_target}
\begin{algorithm}[!b]
    \caption{Target Beta Distribution Generation (reproduced from Algorithm 1 of~\cite{elallaf2026betarisk} with notation corrected)}
    \begin{algorithmic}

    \Require Original image $x$, binary label $l \in \{0, 1\}$, base concentration $K_{base}$, minimum positive risk mean $\mu_{min}$, minimum positive concentration $k_{min}$, distance weight $w_{dist}$, size weight $w_{size}$, and $\epsilon=1e^{-5}$

    \If{$l = 0$}  \Comment{For negative samples, create a low-risk,}
    \State \Comment{high-certainty distribution}
    
        \State $\alpha_t \gets \epsilon$ 
        \State $\beta_t \gets K_{base}$ 

    \Else \Comment{For positive samples (l=1), generate labels}
    \State \Comment{based on crop geometry}
        \State $x' \gets$ random crop of $x$
        
        \State $d_{norm} \gets$ normalized distance of $x'$ from center of $x$
        
        \State $s_{norm} \gets \frac{size(x')}{size(x)}$
        
        \State $influence \gets w_{dist} \cdot (1 - d_{norm}) + w_{size} \cdot s_{norm}$
        
        \State $\mu_t \gets \mu_{min} + (1 - \mu_{min}) \cdot influence$
        
        \State $k_t \gets k_{min} + (K_{base} - k_{min}) \cdot influence$
        
        \State $\alpha_t \gets \mu_t \cdot k_t$
        
        \State $\beta_t \gets \epsilon$

    \EndIf \\

    \Return $(\alpha_t, \beta_t)$ \Comment{Return the target Beta distribution}    
    
    \end{algorithmic}
    \label{alg:beta_label}    
\end{algorithm}

Following BetaRisk~\cite{elallaf2026betarisk}, each binary label is converted into a target Beta via random-crop augmentation. Instead of using static labels, we dynamically create a target Beta distribution, $P_t\sim Beta(\alpha_t, \beta_t)$, for each training sample based on the properties of the random crop augmentation. Specifically, given an input image, we first apply a random crop. The target Beta distribution is, then, generated using \textbf{Algorithm~\ref{alg:beta_label}}. This process acts as a sophisticated form of structured label smoothing, transforming data augmentation from a simple regularizer into a rich source of continuous supervision for risk and uncertainty.

For \textbf{negative samples} (no crash), the objective is to predict low risk with high confidence. The target distribution is therefore constant: $\alpha_t$ is set to a small positive value $\epsilon$ and $\beta_t$ is set to a large value representing high certainty $K_{base}$, creating a distribution sharply peaked at zero.

For \textbf{positive samples} (crash), the target distribution reflects the quality of the visual evidence in the random crop. This is quantified by an \texttt{influence} score, which modulates the target distribution's mean and concentration to generate a supervision signal that is proportional to the information content of the augmented image. The score is a weighted combination of two geometric properties of the crop: its centrality relative to the crash location and its size.

We set the weights to 0.7 for centrality ($w_{dist}$) and 0.3 for relative size ($w_{size}$). This weighting scheme is based on the strong intuition that the visual features most critical to understanding risk are spatially concentrated around the event's location. A crop that is well-centered on the crash point provides the clearest and most relevant evidence, thus deserving a higher \texttt{influence} score and a more confident target distribution. The relative size of the crop provides useful, but secondary, broader context about the surrounding environment. This principled approach transforms data augmentation into a rich source of supervision, teaching the model to dynamically associate higher risk and confidence with visual samples that contain the most informative evidence.

This \texttt{influence} score then modulates the target mean $\mu_{min}$ and the target concentration $k_t$, which in turn define the final Beta parameters. For positive samples, the $\beta_t$ is set to the small constant $\epsilon$, ensuring the distribution is always skewed towards high risk, with the \texttt{influence} score controlling the precise shape and confidence.

\vspace{-1mm}
\section{Post-hoc Calibration}
\label{sec:supp_temperature}
\vspace{-2mm}
\begin{table}[t]
\centering
\caption{Post-hoc temperature scaling. $T$ is the fitted temperature; val$\rightarrow$test transfers a temperature fit on validation, test-oracle fits directly on test (upper bound). Temperature scaling is a no-op for the already-calibrated BetaRisk but recovers STARR\textsubscript{Full}'s calibration without sacrificing Brier or AUC.}
\label{tab:supp_temp}
\vspace{-2mm}
\begin{tabular}{llccc}
\toprule
Model & Variant & $T$ & ECE & Brier \\
\midrule
\multirow{3}{*}{BetaRisk}
 & Uncalibrated      & 1.00 & 0.0569 & 0.1175 \\
 & val$\rightarrow$test & 0.84 & 0.0605 & 0.1182 \\
 & test oracle       & 0.97 & 0.0565 & 0.1176 \\
\midrule
\multirow{3}{*}{STARR\textsubscript{Full}}
 & Uncalibrated      & 1.00 & 0.0616 & 0.1121 \\
 & val$\rightarrow$test & 0.83 & 0.0571 & 0.1125 \\
 & test oracle       & 0.76 & 0.0553 & 0.1130 \\
\bottomrule
\end{tabular}
\vspace{-3mm}
\end{table}

The main-text comparison reports raw, uncalibrated model outputs. Here we show that the small ECE regression under conditioning (\textbf{Section~\ref{sec:main-results}}) is recoverable by a single post-hoc temperature applied to the predicted Beta parameters, fit on a held-out calibration split.

\textbf{Table~\ref{tab:supp_temp}} reports ECE, Brier, and AUC before and after temperature scaling for BetaRisk and STARR\textsubscript{Full}, under two temperature choices: fit on validation and transferred to test, and an oracle temperature fit directly on test (an upper bound on what a single temperature can achieve). Two observations follow.

First, temperature scaling is effectively a no-op for BetaRisk, whose oracle temperature is $T \approx 0.97$. The model is already near its calibration floor, and the honest validation-to-test fit leaves test ECE essentially unchanged. BetaRisk has no calibration headroom to recover.

Second, the same procedure recovers the conditioned model's calibration. STARR\textsubscript{Full}'s ECE drops from 0.0616 to 0.0571 under the validation-fit temperature, matching BetaRisk's calibration, while its Brier (0.1125) and AUC (0.874) are preserved. The regression therefore reflects a recalibratable offset rather than a discriminative deficiency: conditioning improves discrimination and introduces a small, correctable calibration shift, not a genuine loss of calibration quality.

This recalibration is metric-specific. The temperatures above are fit to minimize ECE; temperatures fit to minimize NLL ($T = 2.18$ for BetaRisk, $T = 1.42$ for STARR\textsubscript{Full}) increase ECE for both models. Post-hoc temperature scaling should thus be read as targeted ECE recalibration on a calibration split, not a generic, objective-agnostic improvement.


\begin{table}[!tb]
\centering
\caption{Robustness check: MSCM test locations whose nearest training positive is more than 500\,m away (3\,523 / 15\,981 = 22.0\% of the original MSCM test set; positive rate 0.160 vs.\ 0.201 on the full test set). 
This is a sensitivity analysis under reduced spatial proximity, not a spatially independent hold-out. 
The relative model ordering and the gains of STARR over BetaRisk are preserved.}
\label{tab:supp-buffer500}
\setlength{\tabcolsep}{4.5pt}
\footnotesize
\vspace{-2mm}
\begin{tabular}{lcccccc}
\toprule
Model & Brier $\downarrow$ & AUC $\uparrow$ & ECE $\downarrow$ & F1 $\uparrow$ & Recall $\uparrow$ & NLL $\downarrow$ \\
\midrule
BetaRisk           & 0.0778 & 0.9206 & 0.0296 & 0.6654 & 0.6430 & 0.3284 \\
STARR\textsubscript{Loc}  & \textbf{0.0732} & \textbf{0.9322} & \textbf{0.0274} & 0.6667 & 0.6359 & 0.2948 \\
STARR\textsubscript{Time} & 0.0784 & 0.9263 & 0.0360 & 0.6146 & 0.5595 & 0.2512 \\
STARR\textsubscript{Full} & \textbf{0.0732} & 0.9303 & 0.0354 & \textbf{0.6953} & \textbf{0.6892} & \textbf{0.2687} \\
\bottomrule
\end{tabular}
\end{table}

\begin{table}[!tb]
\centering
\caption{Co-located negative probe. 
Test negatives lying within 100\,m of a training positive ($n=889$ out of 12\,765 test negatives). 
Elevated false-positive rates on these co-located negatives relative to far negatives would be consistent with memorization of crash-neighborhood coordinates. 
We report mean predicted risk and false-positive rates at three operating thresholds for STARR\textsubscript{Loc} and BetaRisk.}
\label{tab:supp-colocated}
\setlength{\tabcolsep}{1pt}
\footnotesize
\vspace{-2mm}
\begin{tabular}{llccccc}
\toprule
Slice & Model & $n$ & Mean risk & FP@0.3 & FP@0.5 & FP@0.7 \\
\midrule
\multirow{2}{*}{All negatives} 
  & STARR\textsubscript{Loc} & 12\,765 & 0.149 & 0.211 & 0.102 & 0.038 \\
  & BetaRisk                & 12\,765 & 0.167 & 0.242 & 0.101 & 0.033 \\
\midrule
\multirow{2}{*}{Negatives $\leq$100\,m} 
  & STARR\textsubscript{Loc} & 889 & 0.362 & 0.565 & 0.298 & 0.118 \\
  & BetaRisk                & 889 & 0.347 & 0.539 & 0.244 & 0.076 \\
\midrule
\multirow{2}{*}{Negatives $>$100\,m} 
  & STARR\textsubscript{Loc} & 11\,876 & 0.133 & 0.184 & 0.087 & 0.032 \\
  & BetaRisk                & 11\,876 & 0.154 & 0.220 & 0.091 & 0.029 \\
\bottomrule
\end{tabular}
\end{table}

\begin{table}[!tb]
\centering
\caption{Mean percentile rank of the true crash time within each location’s own temporal sweep. 
All entries are significant against the null value ($0.5$) at $p \ll 0.001$ except those marked $^\dagger$.}
\label{tab:supp-crash-time-rank}
\small
\vspace{-2mm}
\begin{tabular}{lccc}
\toprule
Model & MSCM test & Oklahoma City & Jacksonville \\
\midrule
BetaRisk (floor) & 0.500 & 0.500 & 0.500 \\
T1 (hour-of-day) & 0.584 & 0.553 & 0.581 \\
T2 (day-of-week) & 0.551 & 0.539$^\dagger$ & 0.533$^\dagger$ \\
T3 (both axes)   & \textbf{0.606} & \textbf{0.565} & \textbf{0.595} \\
\bottomrule
\end{tabular}
\vspace{-2mm}
\end{table}

\begin{table*}[!tb]
\centering
\caption{Global temporal-prior baseline (E2). 
The prior variant freezes STARR\textsubscript{Loc} spatial scores and combines them with a smoothed empirical hour-of-day $\times$ day-of-week prior estimated on the training set:
$\mathrm{score}=\sigma(\alpha\cdot s_{\mathrm{spatial}}+\beta\cdot\log\hat{p}_{\mathrm{emp}}(t)+\gamma)$. 
This is the correct opponent for testing whether STARR\textsubscript{Full} learns more than a shared temporal cycle. 
Negative $\Delta$ (Full $-$ Prior) means the simple prior ranks the true crash time at least as well as the learned temporal stream.}
\label{tab:supp-e2}
\footnotesize
\vspace{-2mm}
\setlength{\tabcolsep}{4pt}
\begin{tabular}{lccccc}
\toprule
City & Prior rank & Full rank & $\Delta$ (Full$-$Prior) & Fusion Brier $\downarrow$ & Fusion AUC $\uparrow$ \\
\midrule
MSCM test & $0.6083\pm0.0000$ & $0.6061\pm0.0003$ & $-0.0021\pm0.0003$ & $0.1092\pm0.0013$ & $0.8710\pm0.0024$ \\
Oklahoma City & $0.5842\pm0.0000$ & $0.5684\pm0.0026$ & $-0.0159\pm0.0026$ & $0.1469\pm0.0057$ & $0.7905\pm0.0182$ \\
Jacksonville & $0.6050\pm0.0000$ & $0.5950\pm0.0008$ & $-0.0100\pm0.0008$ & $0.1397\pm0.0077$ & $0.7810\pm0.0191$ \\
\bottomrule
\end{tabular}
\vspace{-2mm}
\end{table*}

\vspace{-1mm}
\section{Qualitative Temporal Case Studies}
\label{sec:supp_temporal_case_studies}
\begin{figure*}[!tb]
    \centering
    \begin{subfigure}{\linewidth}
        \includegraphics[width=.975\linewidth]{figures/temporal_07_idx1870_no_suptitle.png}\vspace{-1.mm}
        \caption{
        High-risk urban interchange, recorded crash at Saturday 2:30\,AM. STARR's Saturday 3\,AM risk score ($\mu = 1.00$) is consistent with the recorded crash time.
        }
        \vspace{-.5mm}
        \label{fig:temp-high-risk}
    \end{subfigure}

    \begin{subfigure}{\linewidth}
        \includegraphics[width=.95\linewidth]{figures/temporal_02_idx95_no_suptitle.png}\vspace{-1.mm}
        \caption{
        Rural Texas Hill Country location, recorded crash at Sunday 12:20\,AM. BetaRisk predicts essentially zero risk ($\mu = 0.00$); STARR identifies elevated risk specifically at late-night weekend hours.
        }
        \vspace{-.5mm}
        \label{fig:temp-hidden-risk}
    \end{subfigure}


    \begin{subfigure}{\linewidth}
        \includegraphics[width=.975\linewidth]{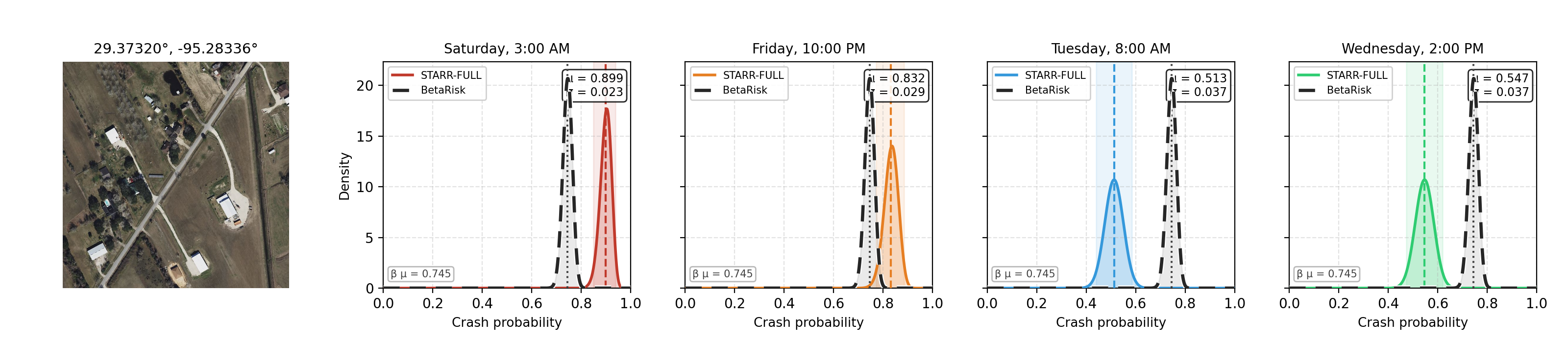}\vspace{-1.5mm}
        \caption{
        Rural farmland location, recorded crash at Thursday 3:05\,PM, a statistically low-risk window. STARR maintains positive classification at the closest analog slot (Wednesday 2\,PM, $\mu = 0.547$) while widening the distribution ($\sigma = 0.037$) to reflect reduced confidence.
        }
        \vspace{-1mm}
        \label{fig:temp-ambiguous}
    \end{subfigure}

    \caption{STARR\textsubscript{Full} Beta distributions (colored) versus BetaRisk (black dashed) at four query times for the same locations. BetaRisk produces a single static distribution, while STARR's risk scores shift with query time through the shared temporal prior. Examples are illustrative.}
    \label{fig:temporal-variation}
\end{figure*}

\vspace{-2mm}
This section expands the three cases summarized in \textbf{Section~\ref{sec:main-results}} and shown in \textbf{Figure~\ref{fig:temporal-variation}}, detailing how STARR's predicted distribution shifts with query time at each location.

\textbf{Precise alignment at a high-baseline location.} At a high-risk urban interchange, STARR's prediction at Saturday 3\,AM saturates at $\mu = 1.000$ with very tight confidence ($\sigma = 0.001$), consistent with the recorded crash time of Saturday 2:30\,AM. The Tuesday 8\,AM prediction at the same location is also high ($\mu = 0.896$) but exhibits noticeably wider uncertainty ($\sigma = 0.019$), indicating that the model is less certain when the temporal context does not match the dominant pattern (\textbf{Figure~\ref{fig:temp-high-risk}}), even at a location with high baseline risk.

\textbf{Hidden risk at a low-baseline location.} At a rural location, BetaRisk predicts essentially zero crash risk. The satellite image alone provides no indication of danger. STARR assigns elevated risk at late-night and weekend hours, with the predicted mean rising to $\mu = 0.712$ at Saturday 3\,AM and falling to $\mu = 0.355$ at Tuesday 8\,AM. The recorded crash at this location occurred at 12:20\,AM on a Sunday, squarely within STARR's elevated-risk window (\textbf{Figure~\ref{fig:temp-hidden-risk}}). This is a case where the shared temporal prior raises the risk score at late-night weekend hours, a pattern that a time-invariant model cannot express.

\textbf{Trustworthy hesitation under unfavorable temporal context.} The third location presents a more challenging case. The recorded crash occurred at Thursday 3:05\,PM, a statistically low-risk window where the dataset's overall crash density is near its minimum (\textbf{Figure~\ref{fig:crash_statistic}}). Despite this unfavorable temporal context, STARR's prediction at the closest analog slot (Wednesday 2\,PM) maintains a positive classification ($\mu = 0.547$) while widening the distribution ($\sigma = 0.037$, compared to $\sigma = 0.023$ at Saturday 3\,AM) to honestly reflect reduced confidence (\textbf{Figure~\ref{fig:temp-ambiguous}}). A deterministic model facing the same situation would either commit to a high-risk prediction (overconfident given the temporal context) or to a low-risk prediction (missing the actual crash); STARR's distributional output expresses the in-between state directly. The distributional output thus expresses an intermediate state that a deterministic score cannot represent.

In each of these examples, STARR's predicted risk shifts toward the recorded crash time in ways that BetaRisk's static, image-only output cannot. The distributional output thus expresses an intermediate state that a deterministic score cannot represent.

\vspace{-1mm}
\section{Crash-Time Alignment Analysis}
\label{sec:supp-alignment}
\vspace{-2mm}
This section provides the detailed temporal-sweep evaluation summarized in the main paper. 
The goal is to measure whether STARR’s predicted risk at a location rises near the true crash time, and to assess how much of that alignment is location-specific versus explained by a shared global temporal cycle.

\subsection{Protocol}
For every positive location we hold the satellite image and geographic coordinate fixed and sweep the query time over the relevant cycle:
\begin{itemize}[leftmargin=*]
\item T1 (hour-of-day): 24 hourly slots,
\item T2 (day-of-week): 7 daily slots,
\item T3 (hour $\times$ day): 168 slots.
\end{itemize}
At each slot we record the predicted Beta mean. 
We then compute the percentile rank of the true crash time within that location’s own sweep. 
The rank is intrinsically normalized by the location’s baseline risk, so only temporal ordering matters. 
A time-invariant model (e.g., BetaRisk) has expected rank $0.5$ by construction.

\subsection{Mean Rank of the True Crash Time}
\textbf{Table~\ref{tab:supp-crash-time-rank}} reports mean percentile ranks on the MSCM test set and on the two held-out cities for which temporal sweeps were computed (Oklahoma City and Jacksonville). 
All T3 ranks are significantly above the chance level of $0.5$ ($p \ll 0.001$). 
Hour-of-day (T1) carries most of the signal; day-of-week (T2) contributes less and does not reach significance on the held-out cities. 
Because the held-out timestamps were never observed during training, above-chance ranks cannot be explained by memorization of training timestamps.

As a bias check, negative locations queried at uniformly random times yield ranks between $0.499$ and $0.506$ for every model, confirming that the metric itself is unbiased.

\subsection{Location-Specificity versus Shared Cycle}
A natural question is whether the temporal stream learns location-specific patterns or simply injects a dataset-level prior (late-night and weekend hours are more dangerous everywhere). 
We test this with a permutation control: for each location we compare the rank of its own crash time against the ranks obtained when crash times are borrowed from other locations and evaluated on the same sweep. 
A positive gap indicates per-location temporal tailoring.

\begin{table}[!tb]
\centering
\caption{Location-specificity gap: own crash-time rank minus mean borrowed-crash-time rank (256 permutations). 
Positive values indicate per-location tailoring. Held-out results pool Oklahoma City and Jacksonville.}
\label{tab:supp-loc-specificity}
\small
\vspace{-2mm}
\begin{tabular}{lcc}
\toprule
Model & MSCM test & Held-out (pooled) \\
\midrule
T1 (hour-of-day) & $+0.033^{*}$ & $-0.002$ \\
T2 (day-of-week) & $+0.019^{*}$ & $+0.004$ \\
T3 (both axes)   & $+0.037^{*}$ & $+0.007^{\sim}$ \\
\bottomrule
\end{tabular}
\par\smallskip
\footnotesize $^{*}$ $p<0.001$. \quad $^{\sim}$ $p=0.023$ (would not survive multiple-comparison correction); other held-out entries are not significant.
\vspace{-2mm}
\end{table}

On the MSCM test set the gap is small but reliable. 
On the held-out cities the gap largely disappears. 
The honest reading is that out-of-distribution temporal alignment is carried mainly by a shared, transferable cycle scaled by each location’s baseline risk, with at most a weak residual location-specific component. 
This is consistent with the global temporal-prior baseline reported in the main paper: STARR\textsubscript{Full} achieves essentially the same temporal ranking as frozen STARR\textsubscript{Loc} scores combined with an empirical hour-of-day $\times$ day-of-week prior.

\subsection{Global Temporal Prior Baseline}
\label{sec:supp-global-prior}
To test whether the learned temporal stream captures more than a shared cycle, we construct a simple baseline that freezes STARR\textsubscript{Loc} scores and fuses them with a smoothed empirical hour-of-day $\times$ day-of-week prior estimated on the training set. 
\textbf{Table~\ref{tab:supp-e2}} shows that this prior baseline matches or slightly exceeds STARR\textsubscript{Full} on temporal ranking (negative $\Delta$) on both in-distribution and held-out data, while achieving comparable or lower Brier score. 
This supports the interpretation that the temporal component of STARR primarily injects a transferable global cycle rather than location-specific temporal interactions.

\subsection{Summary}
The temporal stream produces time-varying risk scores and ranks true crash times above chance on both the MSCM test set and held-out data. The component that transfers under geographic shift is predominantly a shared global cycle rather than fine-grained location-specific temporal interactions.

\begin{table*}[!tb]
\centering
\caption{Full held-out evaluation (2021-2024 FARS positives) including all STARR variants. Results cover the original nine cities plus four additional California and Florida metros (SJC: San Jose, LA: Los Angeles, MIA: Miami, ORL: Orlando). Geo.\ Shift is the Mahalanobis ratio relative to the Texas training distribution. STARR\textsubscript{Full} achieves a lower Brier score than BetaRisk in six of the original nine cities; BetaRisk is stronger on the California cities, and the two methods are essentially tied in Florida. All deep models report 3-seed mean$\pm$std.}
\label{tab:supp-holdout-full}
\vspace{-2.mm}
\label{tab:holdout_full}
\setlength{\tabcolsep}{5.5pt}
\scriptsize
\begin{tabular}{lcccccccc}
\toprule
Metro & Geo. Shift & Model & Brier $\downarrow$ & AUC $\uparrow$ & ECE $\downarrow$ & AUSC $\downarrow$ & F1 $\uparrow$ & Recall $\uparrow$ \\
\midrule

\multirow{5}{*}{OKC} & \multirow{5}{*}{6.74$\times$} & MSCM-MS & 0.1678 & 0.7844 & 0.1471  & 0.0793 & 0.4092 & 0.3440\\
& & BetaRisk & 0.1603±0.0199 & 0.7617±0.0155 & 0.0979±0.0403 & 0.0837±0.0167 & 0.4334±0.0362 & \textbf{0.4513±0.0775}\\
& & STARR\textsubscript{Loc} & \textbf{0.1443±0.0033} & 0.7844±0.0125 & 0.0732±0.0178 & \textbf{0.0608±0.0027} & 0.3197±0.0504 & 0.2494±0.0635\\
& & STARR-Time & 0.1450±0.0229 & \textbf{0.7914±0.0629} & \textbf{0.0700±0.0187} & 0.0664±0.0209 & \textbf{0.4314±0.0763} & 0.4122±0.0551\\
& & {STARR\textsubscript{Full}} & 0.1463±0.0058 & 0.7765±0.0174 & 0.0734±0.0103 & 0.0680±0.0076 & 0.3596±0.0745 & 0.3026±0.1110 \\
\midrule

\multirow{5}{*}{JAX} & \multirow{5}{*}{7.68$\times$} & MSCM-MS & 0.1542 & 0.7777 & 0.1284 & 0.0876 & 0.4858 & 0.4304 \\
 &  & BetaRisk & 0.1416±0.0213 & 0.7779±0.0694 & 0.0856±0.0460 & 0.0781±0.0315 & 0.4558±0.0317 & 0.4191±0.0837 \\
 &  & STARR\textsubscript{Loc} & 0.1473±0.0178 & 0.7748±0.0200 & 0.0998±0.0322 & 0.0831±0.0102 & \textbf{0.4915±0.0184} & \textbf{0.5048±0.0292} \\
 &  & STARR-Time & \textbf{0.1315±0.0178} & \textbf{0.8088±0.0617} & \textbf{0.0469±0.0094} & \textbf{0.0604±0.0189} & 0.4458±0.1058 & 0.3923±0.1169 \\
 &  & STARR\textsubscript{Full} & 0.1505±0.0304 & 0.7764±0.0396 & 0.1010±0.0629 & 0.0828±0.0243 & 0.4808±0.0532 & 0.4872±0.1075 \\
\midrule

\multirow{5}{*}{STL} & \multirow{5}{*}{9.38$\times$} & MSCM-MS & 0.1566 & 0.8033 & 0.1312 & 0.0711 & \textbf{0.4413} & 0.3738 \\
 &  & BetaRisk & 0.1395±0.0110 & 0.7950±0.0377 & 0.0629±0.0094 & 0.0616±0.0130 & 0.3406±0.0809 & 0.2816±0.1045 \\
 &  & STARR\textsubscript{Loc} & \textbf{0.1260±0.0051} & \textbf{0.8357±0.0128} & \textbf{0.0338±0.0050} & \textbf{0.0460±0.0030} & 0.4283±0.0481 & 0.3612±0.0608 \\
 &  & STARR-Time & 0.1315±0.0207 & 0.8160±0.0734 & 0.0557±0.0134 & 0.0524±0.0185 & 0.3149±0.0992 & 0.2359±0.0758 \\
 &  & STARR\textsubscript{Full} & 0.1336±0.0102 & 0.8204±0.0114 & 0.0537±0.0310 & 0.0523±0.0077 & 0.4208±0.0765 & \textbf{0.3857±0.1425} \\
\midrule

\multirow{5}{*}{NASH} & \multirow{5}{*}{9.52$\times$} & MSCM-MS & 0.1723 & \textbf{0.7863} & 0.1552 & 0.0782 & 0.3599 & 0.2919 \\
 &  & BetaRisk & 0.1468±0.0174 & 0.7710±0.0513 & 0.0742±0.0444 & 0.0783±0.0215 & \textbf{0.4154±0.0122} & \textbf{0.3690±0.0279} \\
 &  & STARR\textsubscript{Loc} & 0.1508±0.0156 & 0.7586±0.0538 & 0.0778±0.0129 & 0.0723±0.0186 & 0.3340±0.0271 & 0.2706±0.0223 \\
 &  & STARR-Time & 0.1507±0.0438 & 0.7687±0.1082 & 0.0661±0.0632 & 0.0782±0.0448 & 0.3802±0.1299 & 0.3482±0.1183 \\
 &  & STARR\textsubscript{Full} & \textbf{0.1395±0.0111} & 0.7859±0.0329 & \textbf{0.0505±0.0130} & \textbf{0.0626±0.0094} & 0.4043±0.0770 & 0.3413±0.0761 \\
\midrule

\multirow{5}{*}{TUS} & \multirow{5}{*}{8.24$\times$} & MSCM-MS & 0.1609 & 0.7818 & 0.1448 & 0.0799 & 0.4004 & 0.3100 \\
 &  & BetaRisk & \textbf{0.1390±0.0219} & 0.7940±0.0491 & 0.0677±0.0405 & 0.0659±0.0156 & 0.4383±0.0253 & 0.4012±0.0618 \\
 &  & STARR\textsubscript{Loc} & 0.1402±0.0151 & \textbf{0.8060±0.0413} & \textbf{0.0635±0.0114} & \textbf{0.0613±0.0150} & 0.4554±0.0537 & 0.4324±0.0400 \\
 &  & STARR-Time & 0.1472±0.0213 & 0.7825±0.0603 & 0.0786±0.0278 & 0.0707±0.0181 & 0.4341±0.1288 & 0.4414±0.1753 \\
 &  & STARR\textsubscript{Full} & 0.1498±0.0341 & 0.7989±0.0599 & 0.0821±0.0621 & 0.0697±0.0297 & \textbf{0.4671±0.0699} & \textbf{0.4886±0.0914} \\
\midrule

\multirow{5}{*}{SD} & \multirow{5}{*}{8.29$\times$} & MSCM-MS & 0.1755 & 0.7612 & 0.1495 & 0.0906 & 0.4372 & 0.4063 \\
 &  & BetaRisk & \textbf{0.1547±0.0105} & \textbf{0.8135±0.0200} & \textbf{0.1160±0.0269} & \textbf{0.0670±0.0088} & \textbf{0.5014±0.0223} & 0.6113±0.0111 \\
 &  & STARR\textsubscript{Loc} & 0.1918±0.0361 & 0.7922±0.0355 & 0.1859±0.0522 & 0.1092±0.0416 & 0.4973±0.0312 & 0.7016±0.0790 \\
 &  & STARR-Time & 0.1787±0.0375 & 0.7869±0.0635 & 0.1574±0.0559 & 0.0941±0.0400 & 0.4855±0.0754 & 0.6628±0.0592 \\
 &  & STARR\textsubscript{Full} & 0.1967±0.0142 & 0.7875±0.0473 & 0.1895±0.0103 & 0.1112±0.0141 & 0.4951±0.0587 & \textbf{0.7208±0.0882} \\
\midrule

\multirow{5}{*}{NOLA} & \multirow{5}{*}{6.70$\times$} & MSCM-MS & 0.1823 & 0.7202 & 0.1588 & 0.1089 & 0.4006 & 0.3602 \\
 &  & BetaRisk & 0.1489±0.0086 & 0.7884±0.0150 & 0.0806±0.0163 & 0.0686±0.0057 & 0.4197±0.0304 & 0.4185±0.0392 \\
 &  & STARR\textsubscript{Loc} & 0.1531±0.0258 & 0.7918±0.0504 & 0.0988±0.0509 & 0.0726±0.0259 & 0.4335±0.0276 & 0.4525±0.1022 \\
 &  & STARR-Time & \textbf{0.1365±0.0204} & \textbf{0.8180±0.0486} & \textbf{0.0684±0.0275} & \textbf{0.0585±0.0195} & 0.4633±0.0786 & 0.4597±0.0793 \\
 &  & STARR\textsubscript{Full} & 0.1410±0.0131 & 0.8121±0.0253 & 0.0687±0.0215 & 0.0627±0.0118 & \textbf{0.4788±0.0603} & \textbf{0.4785±0.0757} \\

 \midrule
 \multirow{5}{*}{SJC} & \multirow{5}{*}{8.70$\times$} & MSCM-MS & 0.2231 & 0.7624 & 0.2075 & 0.1322 & 0.4743 & 0.6125 \\
 &  & BetaRisk & \textbf{0.1554±0.0078} & \textbf{0.7996±0.0189} & \textbf{0.1136±0.0142} & \textbf{0.0670±0.0065} & \textbf{0.4857±0.0076} & 0.5646±0.0211 \\
 &  & STARR\textsubscript{Loc} & 0.1851±0.0354 & 0.7796±0.0415 & 0.1584±0.0584 & 0.0973±0.0343 & 0.4694±0.0415 & 0.6269±0.1426 \\
 &  & STARR-Time & 0.1646±0.0287 & 0.7797±0.0610 & 0.1183±0.0415 & 0.0795±0.0280 & 0.4588±0.0701 & 0.5411±0.0461 \\
 &  & STARR\textsubscript{Full} & 0.1993±0.0098 & 0.7673±0.0492 & 0.1858±0.0140 & 0.1145±0.0082 & 0.4639±0.0554 & \textbf{0.6621±0.1040} \\
\midrule
\multirow{5}{*}{MIA} & \multirow{5}{*}{9.15$\times$} & MSCM-MS & 0.1850 & 0.7541 & 0.1595 & 0.1151 & 0.4762 & 0.5263 \\
 &  & BetaRisk & 0.1529±0.0194 & 0.8562±0.0089 & 0.1548±0.0508 & 0.0685±0.0160 & 0.5818±0.0257 & \textbf{0.7887±0.0462} \\
 &  & STARR\textsubscript{Loc} & 0.1510±0.0325 & 0.8622±0.0095 & 0.1435±0.0678 & 0.0690±0.0264 & \textbf{0.5897±0.0294} & 0.7811±0.0776 \\
 &  & STARR-Time & \textbf{0.1468±0.0255} & 0.8579±0.0283 & \textbf{0.1367±0.0485} & \textbf{0.0639±0.0211} & 0.5807±0.0471 & 0.7690±0.0579 \\
 &  & STARR\textsubscript{Full} & 0.1491±0.0311 & \textbf{0.8632±0.0206} & 0.1403±0.0578 & 0.0667±0.0263 & 0.5871±0.0469 & 0.7729±0.0667 \\
 
\midrule
 \multirow{5}{*}{LEX} & \multirow{5}{*}{10.61$\times$} & MSCM-MS & 0.1816 & 0.7217 & 0.1700 & 0.1070 & 0.3158 & 0.2452 \\
 &  & BetaRisk & 0.1476±0.0218 & 0.7566±0.0536 & 0.0809±0.0415 & 0.0847±0.0227 & 0.4161±0.0392 & 0.3654±0.0240 \\
 &  & STARR\textsubscript{Loc} & 0.1512±0.0060 & 0.7413±0.0091 & 0.0914±0.0163 & 0.0837±0.0045 & 0.3298±0.0377 & 0.2660±0.0505 \\
 &  & STARR-Time & \textbf{0.1367±0.0192} & \textbf{0.8030±0.0569} & \textbf{0.0712±0.0099} & \textbf{0.0666±0.0195} & \textbf{0.4573±0.0563} & \textbf{0.4103±0.0505} \\
 &  & STARR\textsubscript{Full} & 0.1435±0.0092 & 0.7776±0.0255 & 0.0749±0.0064 & 0.0707±0.0109 & 0.4053±0.0578 & 0.3397±0.0547 \\
\midrule
\multirow{5}{*}{TUSCA} & \multirow{5}{*}{7.95$\times$} & MSCM-MS & 0.1901 & 0.7183 & 0.1849 & 0.1023 & 0.2735 & 0.1928 \\
 &  & BetaRisk & 0.1736±0.0148 & 0.6368±0.0512 & 0.1140±0.0267 & 0.1306±0.0209 & 0.2213±0.0586 & 0.1667±0.0748 \\
 &  & STARR\textsubscript{Loc} & 0.1632±0.0093 & 0.6811±0.0552 & 0.1211±0.0146 & 0.1081±0.0232 & \textbf{0.3026±0.0438} & 0.2209±0.0410 \\
 &  & STARR-Time & \textbf{0.1586±0.0184} & \textbf{0.7243±0.0762} & \textbf{0.0960±0.0250} & \textbf{0.0906±0.0339} & 0.2902±0.0858 & \textbf{0.2309±0.0846} \\
 &  & STARR\textsubscript{Full} & 0.1654±0.0073 & 0.6866±0.0427 & 0.1233±0.0126 & 0.1062±0.0183 & 0.2034±0.0269 & 0.1345±0.0278 \\

 \midrule
\multirow{5}{*}{LA} & \multirow{5}{*}{8.18$\times$} & MSCM-MS & 0.1832 & 0.7736 & \textbf{0.1582} & 0.0999 & 0.4714 & 0.5044 \\
 &  & BetaRisk & \textbf{0.1739±0.0065} & \textbf{0.8070±0.0050} & 0.1606±0.0295 & \textbf{0.0865±0.0072} & \textbf{0.5182±0.0049} & 0.7131±0.0363 \\
 &  & STARR\textsubscript{Loc} & 0.1972±0.0529 & 0.7893±0.0472 & 0.1950±0.0859 & 0.1148±0.0550 & 0.5008±0.0432 & 0.7276±0.0938 \\
 &  & STARR-Time & 0.1880±0.0339 & 0.8018±0.0602 & 0.1941±0.0524 & 0.1048±0.0399 & 0.5050±0.0713 & 0.7471±0.0835 \\
 &  & STARR\textsubscript{Full} & 0.2006±0.0202 & 0.7931±0.0477 & 0.2058±0.0203 & 0.1130±0.0203 & 0.4995±0.0502 & \textbf{0.7532±0.0749} \\

 \midrule
\multirow{5}{*}{ORL} & \multirow{5}{*}{7.52$\times$} & MSCM-MS & 0.1607 & 0.8089 & 0.1464 & 0.0674 & 0.3947 & 0.3121 \\
 &  & BetaRisk & 0.1358±0.0175 & 0.8158±0.0575 & \textbf{0.0687±0.0154} & 0.0587±0.0169 & 0.5029±0.0799 & 0.5129±0.0915 \\
 &  & STARR\textsubscript{Loc} & 0.1473±0.0194 & 0.8241±0.0113 & 0.1025±0.0452 & 0.0703±0.0172 & 0.5340±0.0255 & \textbf{0.6116±0.1049} \\
 &  & STARR-Time & \textbf{0.1340±0.0221} & \textbf{0.8341±0.0461} & 0.0732±0.0332 & \textbf{0.0540±0.0183} & 0.5151±0.0481 & 0.5472±0.0291 \\
 &  & STARR\textsubscript{Full} & 0.1398±0.0016 & 0.8302±0.0118 & 0.0907±0.0144 & 0.0602±0.0008 & \textbf{0.5376±0.0362} & 0.6004±0.0713 \\
 
\bottomrule

\end{tabular}
\vspace{-1.5mm}
\label{tab:holdout-okc}
\end{table*}

\end{document}